%% file: main.tex
\pdfoutput=1
\documentclass{article}
\usepackage{iclr2027_conference,times}
\usepackage{amsmath,amssymb}
\usepackage{graphicx}
\usepackage{booktabs}
\usepackage{multirow}
\usepackage{float}
\usepackage{wrapfig}
\usepackage{algorithm}
\usepackage[noend]{algpseudocode}
\usepackage{needspace}
\usepackage[hidelinks]{hyperref}
\usepackage{url}

\def\re{R\scalebox{0.8}{E}T\scalebox{0.8}{A}K\scalebox{0.8}{E}}
\def\ada{AdaR\scalebox{0.8}{E}T\scalebox{0.8}{A}K\scalebox{0.8}{E}}
\def\stream{StreamingR\scalebox{0.8}{E}T\scalebox{0.8}{A}K\scalebox{0.8}{E}}
\graphicspath{{figures/}}
\title{Before the Question Arrives:\\
Causal Evidence Budgeting for\\
Streaming Video Understanding}
\author{Xusheng He$^{1,2}$, Wei Liu$^{1}$, Zhengkang Chen$^{1}$, \\
\bf Zhaoyang Xu$^{1}$, Xiaotian Yu$^{2}$, Jianlong Wu$^{1,}$\thanks{Corresponding author.} \\[2pt]
$^{1}$Harbin Institute of Technology, Shenzhen \quad $^{2}$Intellifusion Inc.
}

\iclrfinalcopy
\begin{document}
\raggedbottom
\maketitle

\begin{abstract}
\input{sections/abstract}
\end{abstract}

\input{sections/introduction}

\input{sections/preliminary_figure}
\input{sections/related_work}

\input{sections/preliminary_analysis}
\input{sections/method}
\input{sections/experiments}

\input{sections/conclusion}

\clearpage
\input{sections/reproducibility_statement}
\input{sections/ai_use_statement}
\bibliography{references}
\bibliographystyle{iclr2027_conference}

\clearpage
\appendix
\renewcommand{\thefigure}{S\arabic{figure}}
\renewcommand{\theHfigure}{supp.\arabic{figure}}
\setcounter{figure}{0}
\renewcommand{\thetable}{S\arabic{table}}
\renewcommand{\theHtable}{supp.\arabic{table}}
\setcounter{table}{0}
\input{sections/preliminary_appendix}
\clearpage
\input{sections/method_appendix}
\clearpage
\input{sections/benchmark_tables_appendix}
\clearpage
\input{sections/ablation_appendix}
\clearpage
\input{sections/retake_comparison_appendix}
\clearpage
\input{sections/resource_comparison_appendix}
\end{document}

%% file: sections/abstract.tex
Streaming video understanding is crucial for AI systems to interpret dynamic environments, yet providing accurate, real-time responses remains challenging. Models must process a growing visual history within limited context and memory budgets.
Existing methods reduce this pressure through visual-token compression or key--value (KV) cache management, but they often fix what to retain at frame arrival, before considering earlier and later evidence together. Such early decisions can discard evidence needed by future questions, and later retrieval cannot recover it.
To address this mismatch, we introduce {\stream}, a training-free framework
for causal evidence budgeting that allocates visual-token and KV capacity
over time.
Visual-token capacity is directed toward informative frames to build a
compact evidence pool, from which shared evidence is selected jointly
after more frames arrive.
Then retrieval combines evidence importance with question relevance to build the answer context.
The framework bounds visual-history storage and answer contexts as the
stream grows.
Extensive experiments show that our proposed method achieves state-of-the-art
accuracy of 75.52\% and 81.80\% on OVO-Bench Real-Time and StreamingBench
Real-Time, respectively.

%% file: sections/introduction.tex
\section{Introduction}
\label{sec:introduction}

Streaming video understanding~\citep{lin2024streamingbench,li2025ovobench} requires continuously processing incoming frames
and providing timely, accurate answers to questions that may arrive at any
time, accounting for both ongoing events and earlier observations.
This capability supports applications such as interactive assistants and
continuous monitoring. Multimodal large language models (MLLMs)~\citep{li2024llavaonevision,bai2025qwen25vl,bai2025qwen3vl} are a natural fit for this setting
given their open-ended question answering, but they must store and process a
growing visual history, which requires increasing memory and computation.
To reduce these costs, existing training-free methods compress visual
tokens before language-model prefill or manage key--value (KV)
caches through compression and retrieval~\citep{chen2026streamingtom,zhang2026hermes,di2025rekv}.
However, they leave a key challenge unresolved: how to use limited capacity to preserve information needed by future questions.

\input{sections/overview_figure}

In a streaming setting, deciding what to retain as each frame arrives is difficult: the model lacks 
both later context and knowledge of future questions.
Existing training-free methods rely on different selection signals, such as
visual redundancy for token compression, attention-based importance for KV
retention, or question relevance for KV
retrieval~\citep{chen2026streamingtom,zhang2026hermes,di2025rekv}.
However, under a bounded memory budget, they all consume capacity as frames arrive, and
the question can only take effect after the retained history is fixed.
Such decisions are irreversible, since even accurate retrieval cannot recover
evidence that was already discarded.
The central challenge is therefore how to allocate limited capacity across
arriving frames and accumulating evidence to preserve a history that supports
diverse future questions.

Our analysis of evidence selection in streaming videos reveals three limitations of existing strategies.
First, fixed per-frame token budgets ignore how unevenly visual content
changes: just 20\% of frames account for about 65\% of total frame-to-frame
change.
Second, later frames can make earlier evidence visually redundant, so long-term
retention should not be fixed at frame arrival.
Third, questions are unknown during compression, so it should preserve evidence shared across questions for later retrieval.
These limitations have lasting effects because capacity wasted at input or
evidence lost at retention cannot be recovered at answer time.

To address these limitations, we introduce \textbf{{\stream}}, a training-free
framework for \emph{causal evidence budgeting}. It jointly budgets visual
tokens and KV memory through adaptive allocation and delayed KV selection to
preserve shared evidence for future questions
(Figure~\ref{fig:overview}(a)--(c)).
Before prefill, \emph{adaptive visual-token allocation} transfers capacity from
redundant to more informative frames.
During streaming prefill, \emph{joint KV retention} keeps admitted KVs temporarily
available and delays selection for long-term memory, allowing earlier and later
evidence to compete for shared capacity.
When a question arrives, \emph{question-conditioned KV retrieval} combines the
importance scores used for retention with question relevance to construct compact
answer contexts without replaying or modifying the stored history.
{\stream} bounds visual-history KVs in both persistent storage and answer contexts 
regardless of stream duration.

Extensive experiments demonstrate the effectiveness
of {\stream}.
It achieves state-of-the-art real-time accuracy of
75.52\% on OVO-Bench and 81.80\% on StreamingBench.
On one H100, Qwen3-VL-8B meets 99.83\% of frame deadlines at 2 FPS.
With LLaVA-OneVision-7B at 0.5 FPS, it achieves 148\,ms median TTFT
with a peak GPU memory footprint of 20.2\,GB over 1,024 frames.

Overall, our contributions can be summarized as follows:
\begingroup
\setlength{\leftmargini}{1.8em}
\begin{itemize}
    \item We formulate streaming video memory management as \emph{causal evidence budgeting} and introduce {\stream}, a training-free framework that jointly budgets visual tokens and KV memory to preserve bounded, reusable history before future questions arrive.
    \item Our adaptive visual-token allocation shifts capacity from redundant to informative frames while bounding recent memory. Building on this, delayed episode-level joint KV retention lets accumulated evidence compete for a shared budget, and question-conditioned KV retrieval combines these retention scores with question relevance to assemble compact, bounded answer contexts.
    \item Across four models, {\stream} achieves state-of-the-art real-time
    accuracy, generalizes to offline video understanding, and sustains
    real-time processing with faster responses.
\end{itemize}
\endgroup

%% file: sections/overview_figure.tex
\begin{figure}[tb]
    \centering
    \includegraphics[width=\linewidth]{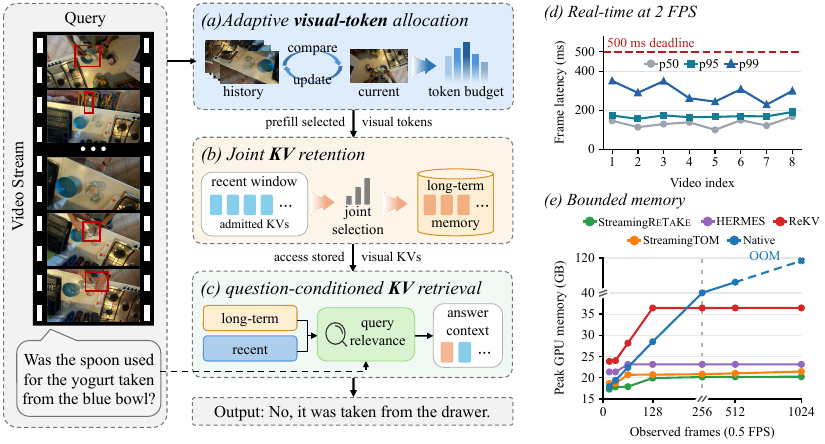}
    
    \caption{(a)--(c) Pipeline of {\stream}.
    (d) {\stream} enables real-time video processing at 2 FPS on Qwen3-VL-8B.
    (e) {\stream} achieves the lowest peak GPU memory among the compared
    streaming methods on LLaVA-OV-7B.}
    \label{fig:overview}
    
\end{figure}

%% file: sections/preliminary_figure.tex
\begin{figure}[!t]
  \centering
  \includegraphics[width=\linewidth]{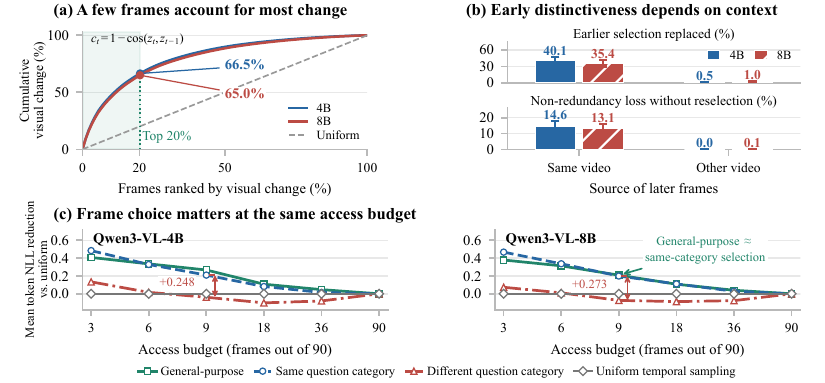}
  \caption{Visual change and evidence selection in Qwen3-VL-4B/8B.
  (a) The 20\% of frames that differ most from their predecessors account for
  about 65\% of total visual change.
  (b) Later context changes which earlier frames remain distinctive.
  Reselection yields higher visual non-redundancy than the original selection.
  (c) Shared frame selection supports full-history response prefixes across
  question categories, but category mismatch weakens this support.}
  \label{fig:preliminary}
\end{figure}

%% file: sections/related_work.tex
\section{Related Work}
\label{sec:related-work}

\subsection{Streaming Video Understanding}

Streaming video understanding requires continuous perception, timely interaction,
and memory of past events. VideoLLM-online, MMDuet, ViSpeak, Streamo, StreamBridge, and StreamReady develop proactive responses and
continuous interaction (\citealt{chen2024videollmonline,wang2024mmduet,fu2025vispeak,xia2025streamo}; \citealt{wang2025streambridge,azad2026streamready}).
StreamChat, Flash-VStream, VideoChat-Online, StreamForest, OASIS, StreamAgent, and Thinking-QwenVL organize history through
structured memory, hierarchical token aggregation, and retrieval (\citealt{xiong2025streamchat}; \citealt{zhang2025flashvstream,huang2025ovbench}; \citealt{zeng2025streamforest,liang2026oasis,yang2025streamagent}; \citealt{zhang2026thinkingqwenvl}).
For resource efficiency, TimeChat-Online, FluxMem, and recurrent attention-based token selection compress visual tokens (\citealt{yao2025timechatonline}; \citealt{xie2026fluxmem}; \citealt{dorovatas2025recurrent}),
StreamingVLM maintains attention sinks with sliding KV windows~\citep{xu2026streamingvlm},
ReKV and LiveVLM retrieve stored video KVs~\citep{di2025rekv,ning2026livevlm}, InfiniPot-V and HERMES maintain bounded or hierarchical
KV memory (\citealt{kim2025infinipotv}; \citealt{zhang2026hermes}), and Memento combines dynamic memory with
question-related selection~\citep{jiang2026memento}.
StreamingTOM uses a fixed per-frame token budget and 4-bit
quantization to reduce processing and storage costs~\citep{chen2026streamingtom}.
StreamKV organizes video into semantic segments and applies layer-adaptive KV
compression and retrieval~\citep{chen2026streamkv}.
MuKV combines patch-, frame-, and segment-level KV compression with
semi-hierarchical retrieval~\citep{xiao2026mukv}.
SimpleStream shows that a sliding recent-frame window provides a strong baseline for current-scene perception~\citep{shen2026simplestream}.
Unlike methods that fix retention at frame arrival or retrieve from unbounded history, {\stream} coordinates adaptive visual-token allocation, delayed episode-level KV retention, and question-conditioned retrieval within bounded memory.

\subsection{Long Video Understanding}

Long-video compression reduces the visual sequence and decoder state needed
to represent extended footage. LongVU, HierarQ, and FastVID exploit spatiotemporal
redundancy or task-aware hierarchical querying to reduce visual tokens (\citealt{shen2024longvu}; \citealt{azad2025hierarq}; \citealt{shen2025fastvid}).
DyCoke combines temporal token merging with dynamic KV reduction,
while HoliTom integrates token merging before and within the
LLM~\citep{tao2025dycoke,shao2025holitom}.
{\re} links visual keyframe selection with pivot-guided KV compression
to reduce temporal and knowledge redundancy~\citep{wang2024retake}.
{\ada} further adapts compression ratios across time and model
layers~\citep{wang2025adaretake}.
These methods expand the video content accommodated within a finite context.
Streaming adds a further challenge: evidence must be selected before later
observations and questions reveal its value. {\stream} addresses this
uncertainty through adaptive visual-token allocation, joint KV retention, and
question-conditioned KV retrieval.

%% file: sections/preliminary_analysis.tex
\section{Preliminary Analysis}
\label{sec:preliminary}

To inform evidence allocation across arriving frames, accumulated history,
and eventual questions, we analyze how visual change, later context, and
question relevance affect selection decisions. We examine 32 unlabeled videos
(16 each from StreamingBench and Video-MME) processed at 1 FPS for 90 seconds
using frozen Qwen3-VL-4B/8B~\citep{bai2025qwen3vl,lin2024streamingbench,fu2024videomme}.

\subsection{A Few Frames Account for Most Changes in Visual Content}
\label{sec:preliminary-write}

Changes in visual content are uneven across frames: the 20\% of frames that
differ most from their predecessors account for about 65\% of the total change.
To quantify this change, let $z_t$ be the normalized mean projected visual
representation of frame $t$. We measure each frame's visual change relative
to its predecessor as $c_t=1-\langle z_t,z_{t-1}\rangle$.
For each video, we rank frames by $c_t$ and measure the share of total
change contributed by the top 20\%. As shown in Figure~\ref{fig:preliminary}(a),
this share is 66.5\% for 4B and 65.0\% for 8B, versus 20\% if change were uniform.

\textbf{Equal token budgets overlook differences in visual change.} A fixed
per-frame allocation assigns equal capacity regardless of how much frames
differ from their predecessors. This motivates allocating more
capacity to frames with greater visual change under a bounded long-run budget.

\subsection{Later Frames Reveal Redundancy in Earlier Evidence}
\label{sec:preliminary-retain}

We ask whether evidence should be selected for long-term memory at arrival
or after observing more frames.
For the same earlier candidate frames, we recompute visual non-redundancy
after adding later frames to the scoring context. Non-redundancy is measured as one minus the maximum cosine
similarity to another context frame, excluding the candidate itself.
For the initial and updated $n$-frame sets $S_0$ and $S_1$,
we measure
\begin{equation}
\mathrm{Replaced}=1-\frac{|S_0\cap S_1|}{n},
\qquad
\mathrm{ScoreLost}=1-
\frac{\sum_{t\in S_0}\nu_t}{\sum_{t\in S_1}\nu_t}.
\label{eq:preliminary-retention-metrics}
\end{equation}
Here, $\nu_t$ is frame $t$'s non-redundancy score against the expanded context
for both sets.

As shown in Figure~\ref{fig:preliminary}(b), later context changes 40.1\% of the
4B selection and 35.4\% of the 8B selection. Keeping the original selection loses
14.6\% and 13.1\% of the reselected set's total non-redundancy score,
respectively. Adding the same number of frames from another video leaves the
selection largely unchanged, with negligible score loss.
Thus, later evidence can influence which earlier observations are selected for
long-term memory.

\textbf{Long-term selection should remain open as evidence accumulates.}
Keeping admitted evidence temporarily available allows earlier and later
observations to compete for shared capacity.

\subsection{Evidence Is Shared Across Questions but Varies in Relevance}
\label{sec:preliminary-read}

Under a fixed frame-access budget, it is unclear whether answer-supporting
evidence is shared across questions or is question-specific.
We compare four selections from the same history at equal capacity.
\emph{General-purpose} selection chooses frames with the highest average
importance for general questions; \emph{same-category} and \emph{different-category}
selection use the target category or another category;
\emph{uniform sampling} selects evenly spaced frames.
Selection and evaluation use disjoint prompt paraphrases; the general-purpose
set is shared across categories within each video.

For question $q$ and selected frames $S$, $L(q,S)$ denotes the mean token
negative log-likelihood (NLL) of a response prefix generated with the full history.
Figure~\ref{fig:preliminary}(c) reports
\begin{equation}
\Delta_{\mathrm{NLL}}(q,S)=L(q,U_n)-L(q,S),\qquad |S|=|U_n|=n,
\label{eq:preliminary-read-gain}
\end{equation}
where $U_n$ is the uniformly sampled $n$-frame set. A positive value means
that the selected context better supports the same response prefix.

Both general-purpose and same-category selection yield positive
$\Delta_{\mathrm{NLL}}$ across all tested sub-full budgets for both models.
At the nine-frame budget, general-purpose selection uses one frame set shared
across categories yet achieves lower NLL than same-category selection for 4B
and similar NLL for 8B. Question relevance still matters.
Different-category selection increases NLL by 0.248 for 4B and 0.273 for 8B
relative to same-category selection, showing that evidence selected for one
category may provide weaker support for another.
These findings motivate preserving shared evidence before questions arrive
and using question relevance to guide later retrieval.

\textbf{From observations to memory design.}
These observations call for allocating capacity to informative frames while
keeping admitted evidence temporarily available. Delaying long-term KV
selection allows earlier and later evidence to compete for shared capacity.
Memory should preserve shared evidence for future questions and use question
relevance to build compact answer contexts.

%% file: sections/method.tex
\section{{\stream}}
\label{sec:method}

\begin{figure}[!t]
\centering
\includegraphics[width=\linewidth]{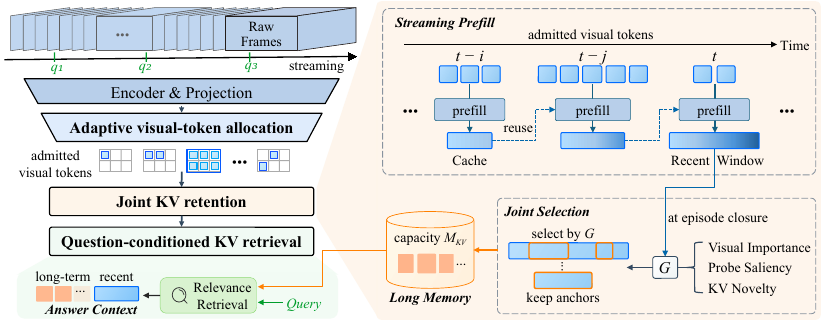}
\caption{Detailed pipeline of {\stream}. Left: adaptive visual-token allocation,
joint KV retention, and question-conditioned KV retrieval. Right: streaming
prefill and joint selection at episode closure; selected KVs enter long-term
memory when their frames leave the recent window.}
\label{fig:method-pipeline}
\end{figure}

As shown in Figure~\ref{fig:method-pipeline}, {\stream} uses recent memory
to keep evidence admitted by visual-token allocation available for joint retention.
Covering the latest $W$ frames, it allows earlier and later evidence to compete
before long-term selection is finalized.
Long-term memory preserves shared evidence for future questions within a capacity
of $M_{\mathrm{KV}}$ visual and control KVs.
Question-conditioned retrieval combines persistent importance with question
relevance to select from this shared history, then adds recent memory to form
the answer context.

\subsection{Adaptive Visual-Token Allocation}
\label{sec:method-write}

\begingroup
\setlength{\intextsep}{6pt}
\begin{wrapfigure}[17]{r}{0.48\textwidth}
\begin{minipage}{\linewidth}
\begin{algorithm}[H]
\caption{Adaptive visual-token allocation}
\label{alg:visual-writing}
\begin{algorithmic}[1]
\Require Frame $X_t$, prior state $\mathsf Z$, credit $C$
\State $(s_t,u_t)\gets\Call{Novelty}{X_t,\mathsf Z}$
\State $r_t\gets\Call{NewRecord}{s_t,\mathsf Z}$
\State $\alpha_t\gets\mathbf1[t=1\lor(r_t\land C=N-B)]$
\If{$\alpha_t=1$} \Comment{Full anchor}
  \State $b_t\gets N$
\Else
  \State $b_t\gets f+\lfloor2(B-f)u_t\rfloor$
\EndIf
\State $b_t\gets\min(N,b_t,B+C)$
\State $C\gets\min(N-B,C+B-b_t)$
\State $I\gets\Call{VisualImportance}{X_t,\mathsf Z}$
\State $\mathcal S_t\gets\Call{TopK}{I,b_t}$
\State $\mathcal S_t\gets\Call{SourceOrder}{\mathcal S_t}$
\State \Return $\mathcal S_t,I|_{\mathcal S_t},\alpha_t,C$
\end{algorithmic}
\end{algorithm}
\end{minipage}
\end{wrapfigure}

\leavevmode{\stream} transfers visual-token capacity from redundant to informative frames under an average budget of $B$ visual tokens per frame. For the projected visual tokens $X_t=\{x_{t,i}\}_{i=1}^{N}$ of frame $t$,
the novelty score $s_t$ measures visual change relative to the preceding frame
and evolving visual prototypes updated as new frames are written.
Its percentile $u_t$ uses past observations, and
$r_t$ indicates a novelty record over up to $W$ preceding frames.

A budget bank carries unused capacity forward through credit
$C\in[0,N-B]$, initialized at $N-B$.
The first frame and novelty records with a full bank receive all $N$ tokens
as complete \emph{anchors} ($\alpha_t=1$). Other frames receive a budget that grows
with $u_t$ from a minimum of $f=\max(1,\lfloor B/2\rfloor)$,
up to $\min(N,B+C)$. Algorithm~\ref{alg:visual-writing} specifies the allocation and
credit update, which keep the long-run average at most $B$ tokens per frame.
\par\endgroup

Given the token budget $b_t$, we select tokens using prototype distance
$\delta^{\mathrm{ref}}$, local change $\delta^{\mathrm{mot}}$, and projected
feature magnitude $\lVert x_{t,i}\rVert_2$.
We use percentile rank $R_{\mathcal A}\in[0,1]$ over a set $\mathcal A$
to align the three signal scales, with higher ranks taking priority.
Visual importance is defined as
\begin{equation}
I_{t,i}=R_{\mathcal U_t}(\delta^{\mathrm{ref}}_{t,i})
       +R_{\mathcal U_t}(\delta^{\mathrm{mot}}_{t,i})
       +R_{\mathcal U_t}(\lVert x_{t,i}\rVert_2),
\label{eq:visual-importance}
\end{equation}
where $\mathcal U_t=\{1,\ldots,N\}$ indexes frame $t$'s visual tokens and
$I=(I_{t,1},\ldots,I_{t,N})$ collects their scores.
We select the top $b_t$ token indices $\mathcal S_t$ by $I_{t,i}$ and restore
source order before prefill.

At each refresh, the prototypes are initialized from the selected tokens after
current-frame scoring. Between refreshes, redundant dropped-token features
update the prototypes, allowing later scoring to incorporate intervening
observations. The first frame initializes the prototypes; novelty records and
the $W$-frame episode limit trigger subsequent refreshes.
Appendix~\ref{app:method-writing} provides details.

\subsection{Joint KV Retention}
\label{sec:method-retain}

To preserve shared evidence for future questions, {\stream} keeps long-term
KV selection open as evidence accumulates.
As shown in the right panel of Figure~\ref{fig:method-pipeline}, streaming prefill appends admitted
KVs to the $W$-frame recent window. Long-term selection is organized into
episodes of at most $W$ frames. At episode closure, earlier and later
candidates compete under a shared retention quota. We use $K$ for the target
average number of retained visual and control KVs per frame.

A fixed query-agnostic probe provides attention-based saliency
$A_{t,i}^{\ell}$ to identify evidence useful across questions.
Persistent importance $G_{t,i}$ combines this signal with visual importance
$I_{t,i}$ and reference-relative KV novelty $D_{t,i}^{\ell}$.
The KV reference holds the KVs of the tokens used to initialize the prototypes
until refresh. Non-anchor residuals compare pre-RoPE keys and values with the
KV reference; anchors receive unit residuals. Across $L$ decoder layers,
\begin{equation}
G_{t,i}=\frac1L\sum_{\ell=1}^{L}R_{\mathcal S_t}(A_{t,i}^{\ell})
       +\frac1L\sum_{\ell=1}^{L}R_{\mathcal S_t}(D_{t,i}^{\ell})
       +R_{\mathcal S_t}(I_{t,i}).
\label{eq:persistent-importance}
\end{equation}
\par\noindent
Each component ranks over that frame's written tokens, yielding a relative
retention priority. All layers share the retained indices.

At episode closure, anchors and frame controls are accounted for first.
Non-anchor tokens with the highest $G$ share the remaining visual quota. Complete anchors are kept even if they exceed the
episode's $K$-based target. Later candidates influence which earlier
tokens earn capacity.

When a frame leaves the recent window, only its KVs selected at episode
closure enter long memory. If long memory exceeds $M_{\mathrm{KV}}$, we evict
non-anchor tokens with the lowest retention priority across long memory
until the limit is met. Anchors are considered only if further
eviction is needed.

\subsection{Question-Conditioned KV Retrieval}
\label{sec:method-read}

When a question arrives, {\stream} combines persistent importance from
retention with question relevance to retrieve long-term evidence for a compact
answer context. It preserves the complete recent window and fills the remaining
capacity with the retrieved evidence. The answer uses a fork of the stream
state, so retrieval and generation leave persistent memory unchanged.
If a question-time frame is supplied, the branch first processes it through
the same visual-token allocation and window updates; recent occupancy $C_R$ is measured
afterward.

Question-conditioned retrieval uses the question as a query to score stored pre-RoPE keys, 
providing a lightweight ranking without replaying the video history. 
Let $a_i^{\ell}(q)$ be the normalized query--key compatibility score for token $i$,
averaged over question tokens and heads. $\mathcal L_q$ denotes the scoring layers,
and $R$ ranks long-term visual tokens:
\begin{equation}
J_i(q)=\frac{1}{|\mathcal L_q|}\sum_{\ell\in\mathcal L_q}R(a_i^{\ell}(q)),
\qquad S_i(q)=R(G_i)+R(J_i(q)).
\label{eq:retrieval-score}
\end{equation}
\par\noindent
Persistent importance $G_i$ favors evidence useful across questions, while
question relevance $J_i(q)$ directs retrieval toward the current question.

If recent memory occupies $C_R$ visual and control KVs, long-term selection
receives $\max(0,M_{\mathrm{KV}}-C_R)$ slots. Candidates are admitted in
descending $S_i(q)$ order with their required controls, then combined with
recent evidence in chronological order.

\textbf{Unified resource guarantees.}
The budget bank links visual-token allocation to persistent storage and the answer context.
These bounds count visual history KVs and frame controls.
Let $C_t$ denote credit after frame $t$. Starting from $C_0=N-B$, the bank
updates $C_t=\min\{N-B,C_{t-1}+B-b_t\}$ and caps admission at
$b_t\leq B+C_{t-1}$, ensuring $0\leq C_t\leq N-B$.
Let $w_t=\min(t,W)$ and
$\mathcal M_t=\mathcal M_t^{\mathrm{long}}\mathbin\Vert\mathcal M_t^{\mathrm{recent}}$.
Summing over the recent window gives
\begin{equation}
|\mathcal M_t^{\mathrm{long}}|\leq M_{\mathrm{KV}},
\qquad |\mathcal M_t^{\mathrm{recent}}|\leq w_t(B+2)+N-B
                               \leq W(B+2)+N-B.
\label{eq:persistent-bound}
\end{equation}
\par\noindent
The two additional KVs per frame are its vision-start/end controls. An
answer branch inherits the bank credit and applies the same window updates
to a question-time frame. Its visual-history answer context satisfies
\begin{equation}
|\mathcal C_q|\leq\max(M_{\mathrm{KV}},C_R)
                 \leq\max\!\left(M_{\mathrm{KV}},W(B+2)+N-B\right).
\label{eq:answer-bound}
\end{equation}
\par\noindent
Thus, $B$ governs both admission and recent-memory residency, while
$M_{\mathrm{KV}}$ caps long-term storage and sets the target answer capacity.
These bounds make visual-history KV storage and answer-context occupancy
independent of stream duration. Appendix~\ref{app:method} provides the algorithms
and proofs.

%% file: sections/experiments.tex
\section{Experiments}
\label{sec:experiments}
\input{sections/main_result_tables}

\subsection{Experimental Setup}
\label{sec:experimental-setup}

\textbf{Benchmarks.}
We evaluate streaming video understanding on OVO-Bench~\citep{li2025ovobench}
and StreamingBench~\citep{lin2024streamingbench}. We consider the Real-Time
Visual Perception and Backward Tracing tasks of OVO-Bench, and the Real-Time
Visual Understanding tasks of StreamingBench, covering both current-scene
perception and access to historical evidence. To assess generalization to
offline video understanding, we additionally evaluate on
MVBench~\citep{li2024mvbench}, Video-MME~\citep{fu2024videomme},
EgoSchema~\citep{mangalam2023egoschema}, and the validation split of
LongVideoBench~\citep{wu2024longvideobench}. They cover temporal understanding, video comprehension,
egocentric reasoning, and long-context reasoning.

\textbf{Models.}
We apply {\stream} to LLaVA-OneVision-7B~\citep{li2024llavaonevision},
Qwen2.5-VL-7B~\citep{bai2025qwen25vl}, and
Qwen3-VL-4B/8B~\citep{bai2025qwen3vl} for streaming evaluation.
Offline evaluation uses LLaVA-OneVision-7B. All backbones remain frozen,
with no additional training. Comparisons include proprietary models,
open-source offline and online models, and training-free streaming methods,
including ReKV~\citep{di2025rekv}, InfiniPot-V~\citep{kim2025infinipotv}, HERMES~\citep{zhang2026hermes}, and
FluxMem~\citep{xie2026fluxmem}.

\textbf{Implementation details.}
Our experiments are conducted on NVIDIA H100 GPUs.
We use $(B,K,W,M_{\mathrm{KV}})=(128,32,8,4894)$ for LLaVA-OV and
$(64,16,16,4096)$ for Qwen2.5-VL-7B as reference settings.
Qwen3-VL-4B/8B share the reference setting $(72,24,32,4096)$.
Reference sampling rates are 0.5 FPS for LLaVA-OV, 1 FPS for Qwen2.5-VL,
and 2 FPS for Qwen3-VL.

\input{sections/efficiency_figure}

\subsection{Main Results}
\label{sec:main-results}
\input{sections/main_results}
\input{sections/offline_result_table}

\input{sections/efficiency_analysis}
\input{sections/ablation_studies}

%% file: sections/main_result_tables.tex
\begin{table}[!t]
\centering
\caption{Accuracy (\%) comparison of streaming video understanding methods on OVO-Bench and StreamingBench. Add-on methods use the preceding backbone. Avg. averages the Real-Time and Backward scores. We report the better HERMES results from its 4K- and 6K-token configurations.}
\label{tab:streaming-results}
\small
\setlength{\tabcolsep}{4pt}
\renewcommand{\arraystretch}{1.00}
\begin{tabular*}{\linewidth}{@{}l@{\hspace{6pt}}c@{\hspace{6pt}}c@{\hspace{12pt}\extracolsep{\fill}}cccc@{}}
\toprule
\textbf{Method} & \textbf{Size} & \textbf{Frames} & \multicolumn{3}{c}{\textbf{OVO-Bench}} & \textbf{StreamingBench} \\
\cmidrule(lr){4-6}\cmidrule(l){7-7}
 & & & \textbf{Real-Time} & \textbf{Backward} & \textbf{Avg.} & \textbf{Real-Time} \\
\midrule
\multicolumn{7}{l}{\textit{Proprietary Models}} \\
Gemini 1.5 Pro & -- & 1\,fps & 69.33 & 62.53 & 65.93 & 75.69 \\
GPT-4o & -- & 64 & 64.46 & 60.75 & 62.61 & 73.28 \\
\midrule
\multicolumn{7}{l}{\textit{Open-source Offline MLLMs}} \\
LongVU & 7B & 1\,fps & 57.40 & 39.49 & 48.45 & -- \\
LLaVA-Video & 7B & 64 & 63.34 & 41.68 & 52.51 & -- \\
InternVL2 & 8B & 64/16 & 60.73 & 44.00 & 52.37 & 63.72 \\
\midrule
\multicolumn{7}{l}{\textit{Open-source Online MLLMs (Training-Based)}} \\
VideoLLM-online & 8B & 2\,fps & 20.79 & 17.73 & 19.26 & 35.99 \\
Dispider & 7B & 1\,fps & 54.55 & 36.06 & 45.31 & 67.63 \\
StreamForest & 7B & 1\,fps & 61.20 & 52.01 & 56.61 & 77.26 \\
Streamo & 7B & 1\,fps & 65.98 & 46.10 & 56.04 & -- \\
\midrule
\multicolumn{7}{l}{\textit{Open-source Online MLLMs (Training-Free)}} \\
LLaVA-OV & 7B & 64 & 63.06 & 43.64 & 53.35 & 71.34 \\
+ ReKV & 7B & 0.5\,fps & 57.33 & 44.16 & 50.75 & 69.22 \\
+ StreamingTOM & 7B & 0.5\,fps & 64.60 & 45.01 & 54.81 & 70.10 \\
+ HERMES & 7B & 0.5\,fps & 66.34 & \textbf{50.20} & \textbf{58.27} & 73.23 \\
\textbf{+ {\stream}} & 7B & 0.5\,fps & \textbf{66.78} & 48.35 & 57.57 & \textbf{73.55} \\
Qwen2.5-VL & 7B & 1\,fps & 59.90 & 44.65 & 52.28 & 73.31 \\
+ InfiniPot-V & 7B & 1\,fps & 65.90 & 47.60 & 56.75 & 76.40 \\
+ HERMES & 7B & 1\,fps & 68.98 & 49.42 & 59.20 & \textbf{79.44} \\
+ FluxMem & 7B & 1\,fps & 67.18 & 47.23 & 57.21 & 76.40 \\
\textbf{+ {\stream}} & 7B & 1\,fps & \textbf{71.01} & \textbf{51.05} & \textbf{61.03} & 77.56 \\
Qwen3-VL & 4B & 1\,fps & 68.23 & 44.73 & 56.48 & 73.24 \\
\textbf{+ {\stream}} & 4B & 1\,fps & \textbf{70.45} & \textbf{52.75} & \textbf{61.60} & \textbf{77.80} \\
Qwen3-VL & 4B & 2\,fps & 70.67 & 50.05 & 60.36 & 78.32 \\
+ HERMES & 4B & 2\,fps & 72.32 & 55.03 & 63.68 & 78.40 \\
\textbf{+ {\stream}} & 4B & 2\,fps & \textbf{75.52} & \textbf{55.11} & \textbf{65.32} & \textbf{81.52} \\
Qwen3-VL & 8B & 1\,fps & 68.89 & 44.76 & 56.83 & 74.12 \\
\textbf{+ {\stream}} & 8B & 1\,fps & \textbf{69.14} & \textbf{53.18} & \textbf{61.16} & \textbf{77.48} \\
Qwen3-VL & 8B & 2\,fps & 68.64 & 47.03 & 57.84 & 78.92 \\
+ HERMES & 8B & 2\,fps & 73.29 & 49.29 & 61.29 & 81.32 \\
\textbf{+ {\stream}} & 8B & 2\,fps & \textbf{74.61} & \textbf{52.32} & \textbf{63.47} & \textbf{81.80} \\
\bottomrule
\end{tabular*}
\end{table}

%% file: sections/efficiency_figure.tex
\begin{figure}[!t]
    \centering
    \includegraphics[width=0.90\linewidth]{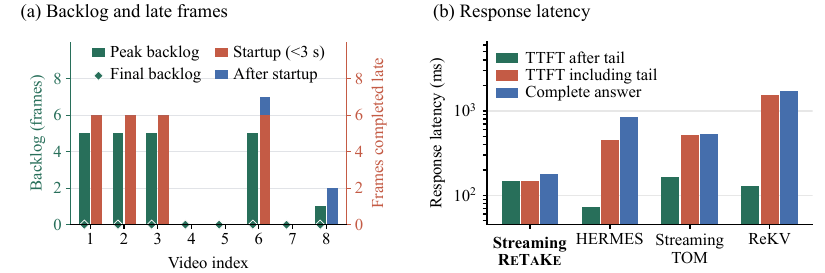}
    
    \caption{Streaming service and response latency.
    (a) Qwen3-VL-8B at 2 FPS: peak/final backlog (left axis) and late frames
    (right axis), split at 3s into startup and post-startup.
    Every video ends with zero backlog.
    (b) LLaVA-OneVision-7B median response latency; ``tail'' denotes pending frames.
    Complete-answer times reflect each method's output length.}
    \label{fig:efficiency-detail}
    
\end{figure}

%% file: sections/main_results.tex
\textbf{Streaming video understanding.}
Table~\ref{tab:streaming-results} shows that {\stream} improves
OVO-Bench average accuracy and StreamingBench accuracy over the
backbones across four configurations, without additional training.
It achieves 75.52\% on OVO-Bench Real-Time with Qwen3-VL-4B and 81.80\%
on StreamingBench with Qwen3-VL-8B, the table's highest real-time accuracies.
The 4B model reaches 81.52\% on StreamingBench, exceeding HERMES by
3.12 percentage points at the same 2-FPS rate.
Gains extend to historical reasoning: Qwen3-VL-4B reaches 65.32\%
OVO-Bench average accuracy, while Qwen3-VL-8B improves Backward Tracing
over HERMES by 3.03 percentage points at the same 2-FPS rate.
At matched backbone and frame settings, {\stream} exceeds HERMES
in OVO-Bench average accuracy by 1.83, 1.64, and 2.18 points on
Qwen2.5-VL-7B and Qwen3-VL-4B/8B, respectively.
These results show causal evidence budgeting supports
current-scene perception and access to earlier events across model families
and sizes.

\textbf{Offline video understanding.}
Table~\ref{tab:offline-results} evaluates whether the same streaming memory
preserves video understanding across temporal scales.
On EgoSchema, {\stream} achieves 63.20\% with LLaVA-OneVision-7B,
the best result among the compared training-free methods, exceeding the
backbone and HERMES by 3.27 and 2.91 percentage points, respectively.
On LongVideoBench validation, it achieves the highest reported accuracy in
the table at 57.00\%, exceeding the backbone by 0.50 points.
On Video-MME, it improves over the backbone by 0.70 points overall and
1.00 point on long videos, reaching 58.37\% and 49.00\%.
It also maintains short-video understanding on MVBench, scoring 56.95\%
compared with the backbone's 57.02\%.
These results show that compact causal memory retains useful
evidence for video understanding beyond streaming benchmarks.

%% file: sections/offline_result_table.tex
\begin{table}[!t]
\centering
\caption{\textbf{Offline video understanding.} Accuracy (\%) on MVBench, EgoSchema, Video-MME, and LongVideoBench validation. Add-on methods use LLaVA-OV-7B. HERMES: best reported results.}
\label{tab:offline-results}
\footnotesize
\setlength{\tabcolsep}{3pt}
\renewcommand{\arraystretch}{1.08}
\begin{tabular*}{\linewidth}{@{}l@{\hspace{8pt}}c@{\hspace{12pt}\extracolsep{\fill}}ccccc@{}}
\toprule
\multirow{2}{*}[-\dimexpr(\aboverulesep+\belowrulesep+\cmidrulewidth)/2\relax]{\textbf{Model}} &
\multirow{2}{*}[-\dimexpr(\aboverulesep+\belowrulesep+\cmidrulewidth)/2\relax]{\textbf{Frames}} &
\multirow{2}{*}[-\dimexpr(\aboverulesep+\belowrulesep+\cmidrulewidth)/2\relax]{\textbf{MVBench}} &
\multirow{2}{*}[-\dimexpr(\aboverulesep+\belowrulesep+\cmidrulewidth)/2\relax]{\textbf{EgoSchema}} &
\multicolumn{2}{c}{\textbf{Video-MME}} & \textbf{LongVideoBench} \\
\cmidrule(lr){5-6}\cmidrule(l){7-7}
 & & & & \textbf{Long} & \textbf{Avg.} & \textbf{Val} \\
\midrule
LLaVA-OV-7B & 64 & 57.02 & 59.93 & 48.00 & 57.67 & 56.50 \\
+ ReKV & 0.5\,fps & 56.83 & 60.70 & 46.89 & 57.74 & 55.80 \\
+ HERMES & 0.5\,fps & \textbf{56.95} & 60.29 & \textbf{49.22} & \textbf{58.85} & -- \\
+ LiveVLM & 0.2/0.5\,fps & -- & 63.00 & 48.80 & 57.30 & 56.10 \\
\textbf{+ {\stream}} & 0.5\,fps & \textbf{56.95} & \textbf{63.20} & 49.00 & 58.37 & \textbf{57.00} \\
\bottomrule
\end{tabular*}
\end{table}

%% file: sections/efficiency_analysis.tex
\subsection{Efficiency Analysis}
\label{sec:efficiency-analysis}

\textbf{Sustained real-time processing.}
{\stream} sustains continuous video ingestion while answering interleaved
questions. We feed Qwen3-VL-8B a wall-clock-paced 2-FPS stream on one H100,
covering eight long videos, 15,638 frames, and 40 questions.
As shown in Figure~\ref{fig:overview}(d), 99.83\% of frames meet the
500\,ms arrival deadline, with a 95th-percentile latency of 179\,ms.
All videos clear their queues and end with zero backlog
(Figure~\ref{fig:efficiency-detail}(a)), showing that ingestion keeps pace
with the stream.

\textbf{Response latency and memory.}
Figure~\ref{fig:efficiency-detail}(b) compares LLaVA-OneVision-7B methods
at 0.5 FPS on one H100.
Across 185 questions from 37 videos, {\stream}'s median time to first token (TTFT) is
148\,ms, including frames pending at question arrival: $3.1\times$,
$3.5\times$, and $10.5\times$ faster than
HERMES, StreamingTOM, and ReKV, respectively.
On a shared video extended to 1,024 frames, its physical GPU memory peak
stays near 20.2\,GB, the lowest among the compared streaming methods
(Figure~\ref{fig:overview}(e)).
Bounded memory and access enable prompt responses.

%% file: sections/ablation_studies.tex
\subsection{Ablation Studies}
\label{sec:ablation-studies}

\input{sections/ablation_tables}

\textbf{Evidence selection across stages.}
Table~\ref{tab:ablation-components} tests selection at each stage.
Adaptive budgets improve accuracy by 1.12 percentage points over a fixed
72-token budget per frame, while importance-based token selection adds 1.04
points over uniform selection.

\textbf{Long-term commitment.}
Arrival-locked retention selects each frame's long-term tokens at arrival,
whereas Full selects jointly at episode closure. Both use the same
scoring rule, writing policy, $(B,K,W)=(72,24,32)$, complete recent KVs,
migration, global eviction, and Read rules, with 4,096 long-memory KVs.
The control assigns each quota increment to the arriving frame, matching
Full's total non-anchor visual quota after anchor and control accounting.
Joint allocation reaches 81.80\%, compared with 80.60\% for
arrival-locked retention and 79.76\% for FIFO eviction.

\textbf{Question-time selection.}
For reading, combining persistent importance and question
relevance achieves 81.80\%, compared with 79.92\% using importance alone and
80.20\% using question relevance alone. The compact combined selection also exceeds full-cache reading by 1.16 points.

\textbf{Resource allocation.}
Table~\ref{tab:ablation-resources} shows that accuracy stays within 0.72 points
of the default when reducing $B$ to 64 or setting $K$ to 16
or 32. Query scoring with the deepest 10\% of layers reaches 81.36\%.
Reducing $W$ to 16 gives 79.44\%, whereas $W=64$ and
$M_{\mathrm{KV}}=2048$ drop to 69.18\% and 70.02\%, respectively.
Both reduce the answer capacity available for long-term evidence;
at nominal allocation, a full recent window exceeds the answer
target in either setting (Appendix~\ref{app:resource-access}).
Increasing $M_{\mathrm{KV}}$ to 8,192 also lowers accuracy by 1.68 points,
favoring balanced capacity allocation.

%% file: sections/ablation_tables.tex
\begin{table}[!htbp]
\centering
\begin{minipage}[t]{0.485\linewidth}
\caption{Component ablations on StreamingBench with Qwen3-VL-8B.}
\label{tab:ablation-components}
\centering
\small
\setlength{\tabcolsep}{2pt}
\renewcommand{\arraystretch}{1.00}
\begin{tabular*}{\linewidth}{@{}l@{\hspace{5pt}}l@{\extracolsep{\fill}}r@{}}
\toprule
Stage & Setting & Acc. (\%) \\
\midrule
\multicolumn{2}{@{}l}{Full {\stream}} & \textbf{81.80} \\
\midrule
\multirow{2}{*}{\emph{Write}} & Fixed token budget & 80.68 \\
 & Uniform tokens & 80.76 \\
\midrule
\multirow{2}{*}{\emph{Retain}} & Arrival-locked retention & 80.60 \\
 & FIFO eviction & 79.76 \\
\midrule
\multirow{3}{*}{\emph{Read}} & Importance only & 79.92 \\
 & Question relevance only & 80.20 \\
 & Full cache & 80.64 \\
\bottomrule
\end{tabular*}
\end{minipage}\hfill
\begin{minipage}[t]{0.485\linewidth}
\caption{Resource sensitivity on StreamingBench with Qwen3-VL-8B.}
\label{tab:ablation-resources}
\centering
\small
\setlength{\tabcolsep}{3pt}
\renewcommand{\arraystretch}{1.00}
\begin{tabular*}{\linewidth}{@{}l@{\extracolsep{\fill}}rr@{}}
\toprule
Setting & Acc. (\%) & $\Delta$ (pp) \\
\midrule
Full {\stream} & \textbf{81.80} & -- \\
\midrule
$B=64$ & 81.12 & $-0.68$ \\
$K=16$ & 81.08 & $-0.72$ \\
$K=32$ & 81.16 & $-0.64$ \\
$W=16$ & 79.44 & $-2.36$ \\
$W=64$ & 69.18 & $-12.62$ \\
$M_{\mathrm{KV}}=2048$ & 70.02 & $-11.78$ \\
$M_{\mathrm{KV}}=8192$ & 80.12 & $-1.68$ \\
Query layers: deepest 10\% & 81.36 & $-0.44$ \\
\bottomrule
\end{tabular*}
\end{minipage}
\end{table}

%% file: sections/conclusion.tex
\section{Conclusion}
\label{sec:conclusion}

We presented {\stream}, a training-free \emph{causal evidence budgeting}
framework for streaming video understanding that coordinates adaptive
visual-token allocation, delayed episode-level joint KV retention, and
question-conditioned KV retrieval. It shifts visual-token capacity toward
visual change while bounding recent memory, allowing accumulated evidence to
compete at episode closure before long-term commitment. At query time,
retrieval combines these retention scores with question relevance to assemble
compact answer contexts, keeping both persistent storage and answer contexts
bounded as streams grow. Across four video MLLM backbones, {\stream}
consistently improves streaming accuracy, transfers effectively to offline
long-video understanding, and sustains real-time throughput with low response
latency and bounded GPU memory.

%% file: sections/reproducibility_statement.tex
\subsection*{Reproducibility statement}
The main text describes the proposed method, evaluation protocols, and
experimental settings. The appendix provides detailed algorithms,
resource-bound derivations, preliminary-analysis protocols, ablation settings,
and additional results.

%% file: sections/ai_use_statement.tex
\subsection*{AI use statement}
We used generative AI tools to improve the manuscript's language, organization,
and presentation of research ideas; to assist with implementing methods and
evaluation code; and to analyze and interpret experimental results.
The authors reviewed and revised the AI-assisted material and take
responsibility for the final text, code, analyses, and claims.

%% file: sections/preliminary_appendix.tex
\section{Preliminary Analysis: Protocols and Additional Results}
\label{app:preliminary}

\subsection{Data and Setup}

Both models use the same 32-video sample, balanced equally between
StreamingBench and Video-MME. Videos of at least 90 seconds are selected by a
fixed seeded hash ordering of source and relative path. Each contributes its
first 90 seconds at 1 FPS. Frame groups are encoded individually and comprise
one frame and its corresponding visual KVs. The image processor uses a pixel
budget of 357,376. All projected visual tokens and their causal KVs are retained.
The study uses raw videos and generic prompts independently of benchmark
questions and annotations.

\subsection{Visual Change and Retention}
\label{app:retention-protocol}

For normalized mean projected visual features $z_t$, adjacent change is
$c_t=1-\langle z_t,z_{t-1}\rangle$. The top-20\% share sums the largest
18 changes among the 89 frames with a predecessor and divides by the total
change within each video.
This share is 66.5\% for 4B and 65.0\% for 8B.

Retention candidates are indexed $t\in\{30,\ldots,59\}$ in the 90-frame
sequence, starting from zero. For each candidate, let $P_t$ contain its
preceding 30 frames and $F_t(h)$ its next $h$ frames. Its arrival-time and
future-informed visual non-redundancy scores are
\begin{equation}
\nu_t^W=1-\max_{s\in P_t}\langle z_t,z_s\rangle,
\qquad
\nu_t^R(h)=1-\max_{s\in P_t\cup F_t(h)}\langle z_t,z_s\rangle.
\end{equation}
A high score means that even the most similar context frame differs from the
candidate. The top-$n$ sets under the two scores are $S_W$ and $S_R(h)$.
At the primary setting, $n=6$ and $h=30$. Selected-frame replacement and
score loss without updating are
\begin{equation}
T(h)=1-\frac{|S_W\cap S_R(h)|}{n},
\qquad
D(h)=100\left(1-
\frac{\sum_{t\in S_W}\nu_t^R(h)}{\sum_{t\in S_R(h)}\nu_t^R(h)}\right).
\end{equation}
Figure~\ref{fig:preliminary}(b) shows $100T$ and $D$. Both selections are scored
against the same expanded context; the ratio is computed within each video
before averaging. For the cross-video control, future frames come from a
different video in the same source at the corresponding timestamps, while
the target candidates and their past contexts remain unchanged.

\begin{figure}[t]
  \centering
  \includegraphics[width=\linewidth]{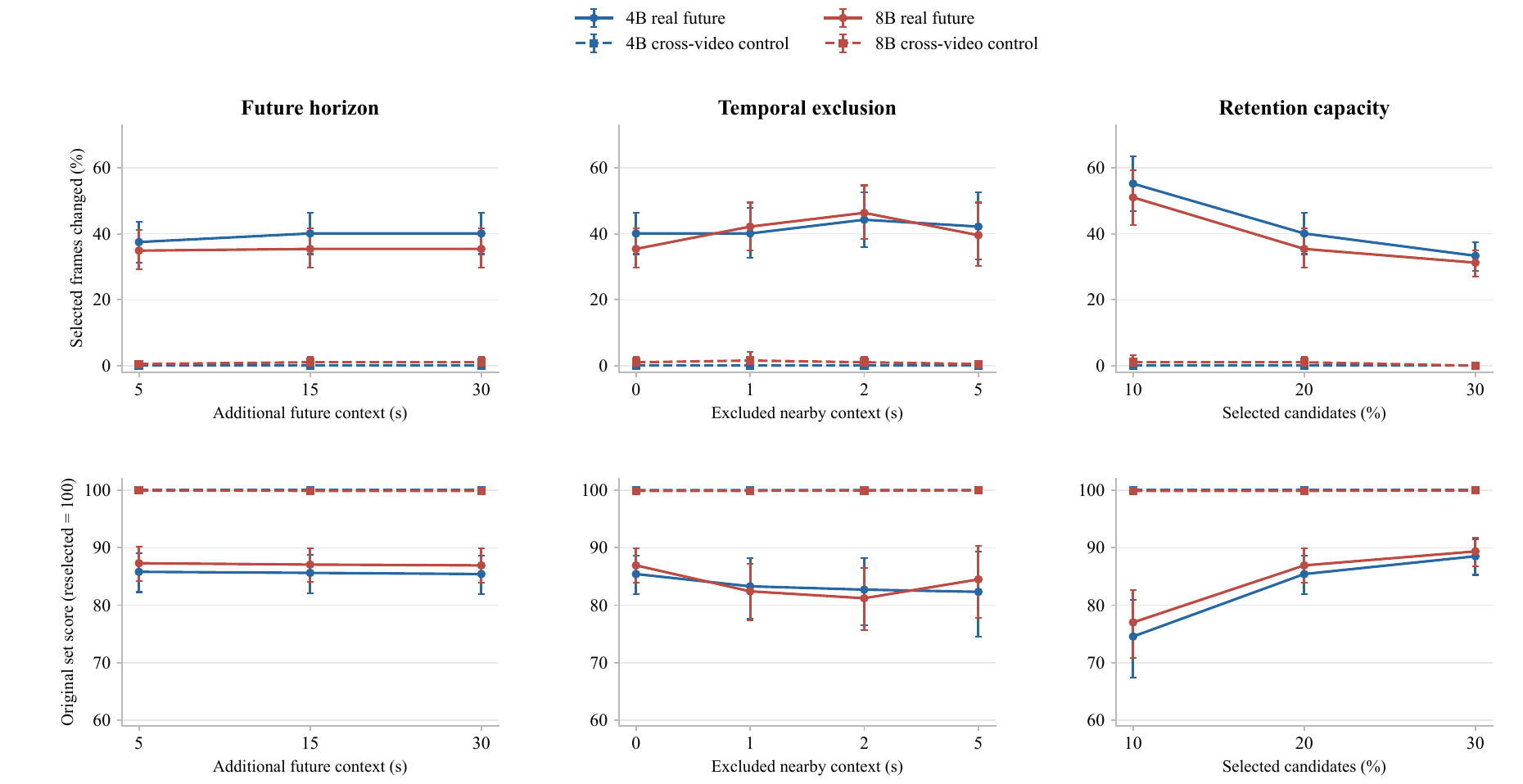}
  \caption{Earlier selections change with later context across horizons and budgets.
  Columns vary one factor, holding others at a 30-second horizon,
  zero exclusion gap, and 20\% retention. Top: selected-frame replacement.
  Bottom: the original selection's non-redundancy score relative to reselection
  at 100, equal to $100-D$. Solid curves use same-video future context; dashed
  curves use source-matched other-video context.}
  \label{fig:retention-sensitivity}
\end{figure}

Figure~\ref{fig:retention-sensitivity} varies the future horizon over 5, 15,
and 30 seconds, the temporal exclusion gap over 0, 1, 2, and 5 seconds, and
the retention fraction over 10\%, 20\%, and 30\%. An exclusion gap $g$ removes
the nearest $g$ frames on each side of a candidate from its comparison context.
The 4B control replaces 0.5\% of selected frames in the main comparison
and 0.0\% at the corresponding sensitivity setting, which uses a separate
control measurement. Score measurements are
unchanged between the two figures.

\subsection{Behavioral Influence and Cross-Fitted Selection}
\label{app:read-protocol}

\begin{figure}[t]
  \centering
  \includegraphics[width=\linewidth]{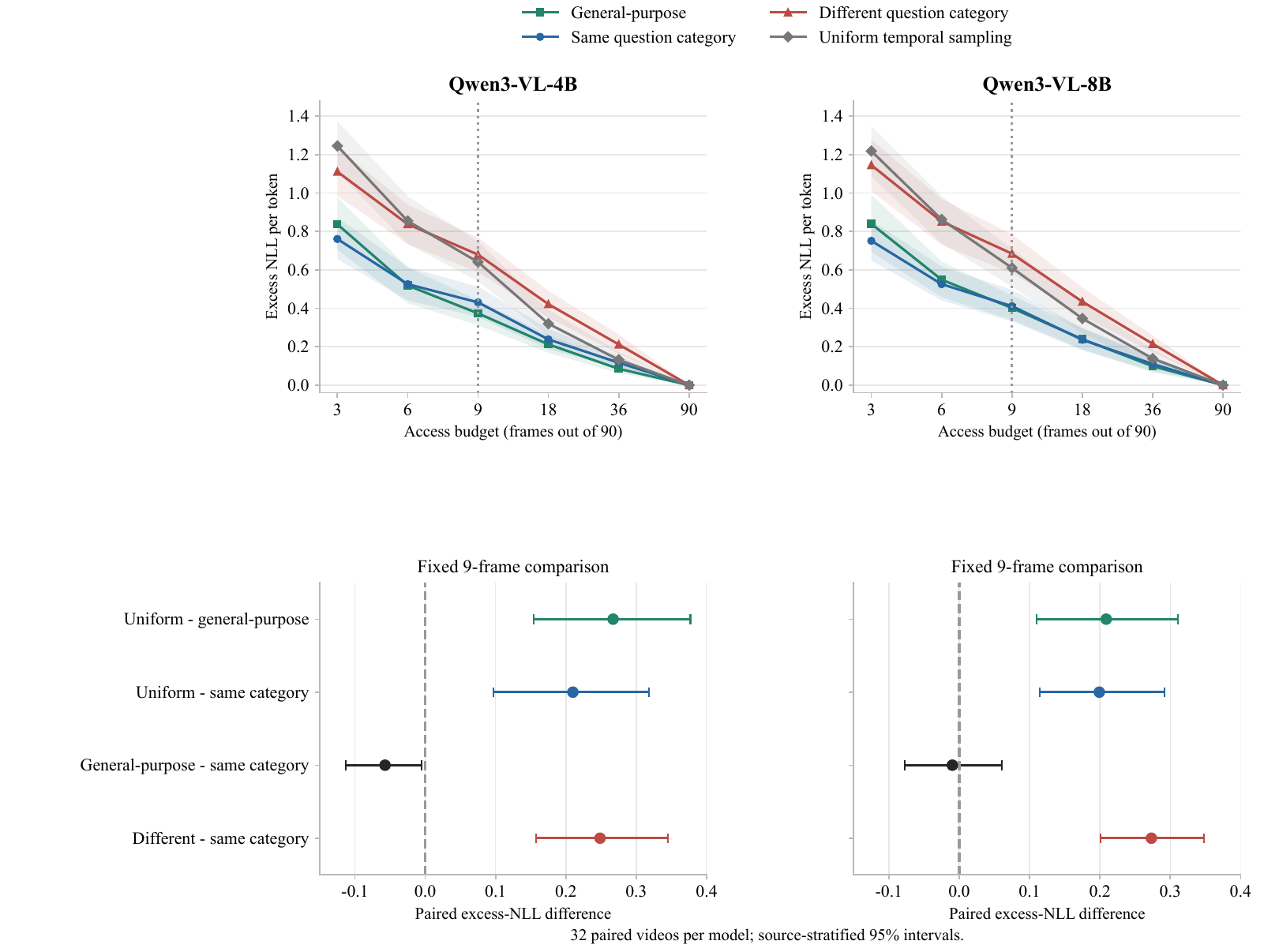}
  \caption{Evidence composition and exposed capacity both affect support.
  Top: excess mean token NLL at all six tested budgets; the vertical dotted
  line marks nine frames. Bottom: nine-frame comparisons. Budgets are equally
  spaced discrete categories; connecting lines guide the eye.}
  \label{fig:read-sensitivity}
\end{figure}

The six question categories concern people and objects; actions and
interactions; text, numbers, and symbols; spatial relations; visual attributes;
and changes and events. Each has three fixed paraphrases. For every prompt $q$,
the model deterministically generates a full-history response prefix
$y_q^{\mathrm{full}}$ of up to 16 tokens. With $e_t$ denoting the visual KVs
of frame $t$, frame influence is
\begin{equation}
I_q(t)=\operatorname{NLL}(y_q^{\mathrm{full}}\mid q,H_T\setminus e_t)
      -\operatorname{NLL}(y_q^{\mathrm{full}}\mid q,H_T).
\end{equation}
For response tokens $y_1,\ldots,y_m$, the NLL is
$-m^{-1}\sum_{j=1}^{m}\log p(y_j\mid y_{<j},q,S)$, using natural logarithms
and teacher forcing. It averages over response tokens and measures
fidelity to this fixed response prefix.

For held-out slot $p$, same-category selection averages the other two
paraphrases in that question's category. General-purpose
selection pools the 12 remaining prompts across all six categories:
\begin{equation}
I_{-p}^{\mathrm{pool}}(t)=\frac{1}{12}\sum_{k=1}^{6}\sum_{r\ne p}I_{k,r}(t).
\end{equation}
It selects the top-$n$ frame set and uses that same set for all six held-out
categories in the fold. Selection and evaluation use disjoint paraphrases
of the same categories. Different-category evaluation averages the five
nonmatching category selections for each held-out prompt. Uniform sampling
selects frame $\lfloor(j+0.5)90/n\rfloor$, for $j=0,\ldots,n-1$.

The intervention masks unselected visual KVs at answer time while retaining
the full cache, all 180 nonvisual frame controls, and the original positions.
Hidden states and cached values were computed from the full causal history.
This isolates answer-time access to contextualized evidence. Each video
contributes 18 held-out prompt measurements per condition and budget.

\subsection{Read Comparisons and Capacity Sensitivity}

The access budgets are 3, 6, 9, 18, 36, and 90 frame groups.

Let $L(q,S)=\operatorname{NLL}(y_q^{\mathrm{full}}\mid q,S)$ be mean token NLL.
Excess NLL is $L(q,S)-L(q,H_T)$.
Figure~\ref{fig:preliminary}(c) plots
$L(q,S_{\mathrm{uniform}})-L(q,S)$; positive values favor selection over uniform
sampling. The full-history baseline cancels in this difference and the
category-mismatch gap.

Across all five sub-full budgets and both models, general-purpose and
same-category selection have lower mean loss than uniform sampling, and
same-category selection has lower mean loss than different-category selection.
The relative ordering of general-purpose and same-category selection varies
with capacity: same-category selection is better at three frames, while pooling
is competitive at nine frames. Every adjacent capacity increase reduces excess
NLL for every condition and both models.
At 36 frames, pooled loss is 0.0850/0.0985 for 4B/8B; full exposure at 90 frames
gives zero excess loss by definition. These measurements quantify the joint
influence of evidence selection and capacity on behavioral fidelity.

\clearpage
\subsection{Visual Change Across More Videos and Benchmarks}
\label{app:preliminary-change-240}

We extend the visual-change analysis in Section~\ref{sec:preliminary-write}
to 240 unlabeled videos, with 60 each from StreamingBench, Video-MME,
LongVideoBench, and OVO-Bench~\citep{lin2024streamingbench,fu2024videomme,wu2024longvideobench,li2025ovobench}.
Videos are selected by deterministic hash ordering and encoded with frozen
Qwen3-VL-8B at 1 FPS for up to 15 minutes (mean 425 frames).

Using the same adjacent-frame change $c_t$, the top-$k$\% share sums
the largest $\lceil(T-1)k/100\rceil$ changes among a video's $T-1$ transitions
and divides by its total change. We average these shares over videos;
95\% confidence intervals use $1.96$ times the standard error.

\begin{figure}[!htbp]
  \centering
  \includegraphics[width=0.65\linewidth]{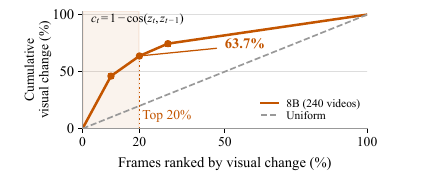}
  \caption{Visual change remains concentrated across 240 videos.
  Markers show the measured top-10\%, 20\%, and 30\% shares with 95\%
  confidence intervals; connecting lines guide the eye. The dashed line
  represents uniform change.}
  \label{fig:preliminary-change-240}
\end{figure}

As shown in Table~\ref{tab:preliminary-change-240} and
Figure~\ref{fig:preliminary-change-240}, the top 20\% of frames account for
$63.7\%\pm1.9\%$ of total visual change, compared with 20\% under uniform
change. This concentration holds across all four benchmarks, with mean
shares ranging from 59.6\% to 66.8\%.

\begin{table}[htbp]
\centering
\caption{\textbf{Visual-change concentration across 240 unlabeled videos from four benchmarks} (Qwen3-VL-8B, 1 FPS, up to 15 minutes per video). Shares (\%) report mean $\pm$ 95\% confidence interval; uniform change corresponds to $k$\% for the top-$k$\% frames.}
\label{tab:preliminary-change-240}
\small
\setlength{\tabcolsep}{4pt}
\begin{tabular*}{\linewidth}{@{}l@{\extracolsep{\fill}}rrrrrr@{}}
\toprule
\textbf{Benchmark} & \textbf{\#Videos} & \textbf{Mean frames} & \textbf{Top 10\%} & \textbf{Top 20\%} & \textbf{Top 30\%} & \textbf{Top-20\% $>$ 50\%} \\
\midrule
StreamingBench & 60 & 563 & 46.1 $\pm$ 4.5 & 63.1 $\pm$ 4.3 & 73.3 $\pm$ 3.6 & 71.7\% \\
Video-MME & 60 & 503 & 46.9 $\pm$ 3.2 & 66.8 $\pm$ 2.9 & 78.1 $\pm$ 2.4 & 93.3\% \\
LongVideoBench & 60 & 387 & 48.5 $\pm$ 4.4 & 65.5 $\pm$ 4.1 & 76.6 $\pm$ 3.2 & 83.3\% \\
OVO-Bench & 60 & 246 & 42.9 $\pm$ 3.9 & 59.6 $\pm$ 4.0 & 70.3 $\pm$ 3.5 & 65.0\% \\
\midrule
\textbf{All 4 Benchmarks} & \textbf{240} & \textbf{425} & \textbf{46.1 $\pm$ 2.0} & \textbf{63.7 $\pm$ 1.9} & \textbf{74.6 $\pm$ 1.7} & \textbf{78.3\%} \\
\bottomrule
\end{tabular*}
\end{table}

%% file: sections/method_appendix.tex
\section{{\stream}: Additional Details}
\label{app:method}

\subsection{Visual Novelty, Reference Refresh, and Budget Accounting}
\label{app:method-writing}

Let $X_t=\{x_{t,i}\}_{i=1}^{N}$ be the projected visual tokens of frame $t$
and $\mathcal P_t=\{p_j\}$ the reference before frame $t$.
For $t>1$, we measure adjacent-frame change, reference departure, and token novelty:
\begin{equation}
\begin{aligned}
d_t^{\mathrm{adj}}&=1-\cos\!\left(\operatorname{mean}(X_t),
                                      \operatorname{mean}(X_{t-1})\right),\\
d_t^{\mathrm{ref}}&=1-\cos\!\left(\operatorname{mean}(X_t),
                                      \operatorname{mean}(\mathcal P_t)\right),\\
d_t^{\mathrm{tok}}&=\operatorname{TopMean}_i
                    \left[1-\max_j\cos(x_{t,i},p_j)\right].
\end{aligned}
\label{eq:visual-change}
\end{equation}
$\operatorname{TopMean}$ averages values at or above their median. Each
signal is calibrated with a causal histogram CDF, and the combined score
$s_t$ is mapped to novelty quantile $u_t$:
\begin{equation}
s_t=\sum_{c\in\{\mathrm{adj},\mathrm{ref},\mathrm{tok}\}}
      \widehat F_{c,t-1}(d_t^c),
\qquad u_t=\widehat F_{s,t-1}(s_t).
\label{eq:novelty-quantile}
\end{equation}
Histograms update after frame $t$; allocation uses the current observation
and prior statistics.

\textbf{Budget bank and allocation.}
Let $C_{t-1}$ be the credit available before frame $t$ and $\widehat b_t$
its requested token count. The bank caps the request by the base allowance
$B$ plus available credit, then saves the unspent balance up to
$C_{\max}$:
\begin{equation}
b_t=\min(\widehat b_t,B+C_{t-1}),
\qquad C_t=\min(C_{\max},C_{t-1}+B-b_t).
\label{eq:budget-bank}
\end{equation}
We initialize $C_0=C_{\max}=N-B$ to fund the first full frame.
Requests $\widehat b_t$ follow these rules.

For $t>1$, define the novelty-record indicator over available preceding scores as
\begin{equation}
r_t=\mathbf{1}\!\left[s_t>\max_{\max(1,t-W)\leq j<t}s_j\right].
\end{equation}
The first frame receives a full allocation. Subsequently, the full-anchor
indicator is
\begin{equation}
\alpha_t=\mathbf{1}[r_t=1\ \land\ C_{t-1}=C_{\max}],\qquad t>1,
\quad \alpha_1=1.
\end{equation}
With $f=\max(1,\lfloor B/2\rfloor)$ and $v=B-f$, the requested
visual allocation is
\begin{equation}
\widehat b_t=
\begin{cases}
N, & \alpha_t=1,\\
\min(N,f+\lfloor2v u_t\rfloor), & \alpha_t=0.
\end{cases}
\label{eq:requested-budget}
\end{equation}
Algorithm~\ref{alg:visual-writing} applies this request and bank cap with
mutable credit $C$; the full update appears in Algorithm~\ref{alg:frame-update}.
An unfunded record closes the preceding episode and refreshes the working
reference with its adaptively selected tokens. After $W$
frames, the next frame starts a new episode and refreshes the reference.
Only the first frame and fully funded records receive anchor protection.

A reference refresh initializes $\mathcal P_{t+1}$ from the current selected
visual tokens and saves the decoder KVs produced by those same tokens.
Between refreshes, the more redundant half of dropped tokens update their
nearest visual prototypes through a nonnegative similarity-weighted running
mean; the saved reference KVs remain fixed. These updates operate in projected
visual space, using the dropped tokens' pre-decoder features. The KV reference
supplies the residuals in Equation~\ref{eq:kv-residual} until the next refresh.
With value-only residuals, $D_{t,i}^{\ell}$ uses only the value term.

The allocation in Equation~\ref{eq:budget-bank} is equivalent to
\begin{equation}
b_t=\begin{cases}
\widehat b_t,&\widehat b_t\leq B,\\
B+\min(C_{t-1},\widehat b_t-B),&\widehat b_t>B.
\end{cases}
\end{equation}
Since $b_t\leq B+C_{t-1}$ and $C_0=N-B\geq0$, credit remains
nonnegative. The bank update also gives
$C_t\leq C_{t-1}+B-b_t$. Summing over $t=1,\ldots,T$ yields
\begin{equation}
\sum_{t=1}^{T}b_t\leq TB+C_0-C_T\leq TB+C_0.
\end{equation}
Consequently, $\limsup_{T\to\infty}T^{-1}\sum_{t=1}^{T}b_t\leq B$.
Initial credit covers the first full anchor.

\textbf{Rolling-window memory guarantees.}
\label{app:window-bound}
The same recurrence constrains any contiguous interval of admitted frames.
Since $0\leq C_s\leq C_{\max}=N-B$ and
$b_s\leq B+C_{s-1}-C_s$, summing over $s=a,\ldots,t$ gives
\begin{equation}
\sum_{s=a}^{t}b_s
\leq (t-a+1)B+C_{a-1}-C_t
\leq (t-a+1)B+N-B.
\label{eq:window-budget}
\end{equation}
For $w_t=\min(t,W)$, recent memory holds these last $w_t$ frames at their
write-stage resolution, together with two vision controls per frame. Therefore,
\begin{equation}
\begin{aligned}
|\mathcal M_t^{\mathrm{recent}}|
&=\sum_{s=t-w_t+1}^{t}(b_s+2)\\
&\leq w_t(B+2)+C_{t-w_t}-C_t\\
&\leq w_t(B+2)+N-B
 \leq W(B+2)+N-B.
\end{aligned}
\label{eq:recent-window-bound}
\end{equation}
The window can include the first full anchor: its initial credit is already
covered by $C_0$. Combining the recent bound with long-memory capacity yields
\begin{equation}
|\mathcal M_t|\leq M_{\mathrm{KV}}+W(B+2)+N-B.
\label{eq:total-persistent-bound}
\end{equation}
An answer branch copies the current bank credit and allocation state. Any
question-time frame is admitted through that bank, so its branch history
satisfies Equation~\ref{eq:window-budget} as well. With $C_R$ recent KVs,
control-aware retrieval adds at most $\max(0,M_{\mathrm{KV}}-C_R)$ long-term
KVs, establishing Equation~\ref{eq:answer-bound}. The same writing budget
therefore bounds admission, persistent memory, and the answer context.

\subsection{Token Scoring and Ranking}
\label{app:method-ranking}

In Equation~\ref{eq:visual-importance}, $\delta^{\mathrm{ref}}$ is cosine
distance to the nearest reference prototype, and $\delta^{\mathrm{mot}}$ is
cosine distance to the best match in the corresponding $3\times3$ neighborhood
of the preceding frame. Visual importance is computed over all $N$ tokens;
the top $b_t$ are restored to source order before language-model inference.

The selected tokens are processed with the causal cache, their vision-start/end
controls, and a fixed query-agnostic probe. Probe attention supplies
$A_{t,i}^{\ell}$; probe tokens are discarded after scoring. For a non-anchor
frame, let $\rho_t<t$ be the preceding reference-refresh frame. Its saved
visual KVs, indexed by $j\in\mathcal S_{\rho_t}$, define
\begin{equation}
D_{t,i}^{\ell}=\tfrac12\left(
\min_j[1-\cos(\widetilde K_{t,i}^{\ell},\widetilde K_{\rho_t,j}^{\ell})]
+\min_j[1-\cos(V_{t,i}^{\ell},V_{\rho_t,j}^{\ell})]\right).
\label{eq:kv-residual}
\end{equation}
Keys $\widetilde K$ are taken before rotary position encoding. Full anchors
receive a unit residual.

For a nonempty visual-index set $\mathcal A$ of size $m$, let
$n_{<}(i)=|\{j\in\mathcal A:v_j<v_i\}|$ and
$n_{=}(i)=|\{j\in\mathcal A:v_j=v_i\}|$. The percentile operator is
\begin{equation}
R_{\mathcal A}(v_i)=
\begin{cases}
\displaystyle\frac{n_{<}(i)+\tfrac12(n_{=}(i)-1)}{m-1},&m>1,\\[4pt]
\tfrac12,&m=1.
\end{cases}
\label{eq:percentile-rank}
\end{equation}
Thus, tied values receive their average zero-based rank divided by $m-1$;
a constant vector receives $0.5$ throughout. Top-$k$ selection breaks score
ties by source order, using chronological frame order before within-frame
token order when candidates span frames.

Equation~\ref{eq:visual-importance} ranks each component over all $N$ visual
tokens, including on full-anchor frames. Equation~\ref{eq:persistent-importance}
ranks each layer's attention and residual over the $b_t$ written visual tokens,
and re-ranks their stored $I_{t,i}$ values over that same set. Vision controls
and probe tokens are excluded from these ranking domains. On the first frame,
the absent reference and preceding frame give
$\delta^{\mathrm{ref}}_{1,i}=\delta^{\mathrm{mot}}_{1,i}=1$, so
$I_{1,i}=1+R_{\mathcal U_1}(\lVert x_{1,i}\rVert_2)$.
Full anchors also have $D_{t,i}^{\ell}=1$, contributing $0.5$ after ranking.
The same tie rule applies to the resident long-term visual candidates in
Equation~\ref{eq:retrieval-score}.

\subsection{Episode Allocation}
\label{app:method-retention}

For a closed episode $E$ of $T_E$ frames, let
$Q_E=\lfloor K T_E\rfloor$ and $A_E$ the full-anchor visual-plus-control
cost. For $n_E$ non-anchor frames with two controls each, the visual quota is
\begin{equation}
Q_E^{\mathrm{visual}}=\max(0,Q_E-A_E-2n_E).
\end{equation}
The highest-$G$ non-anchor visual tokens share this allowance across the
episode, and each anchor receives its complete KVs, including when anchor
cost exceeds the target $Q_E$. Allocation is determined
at closure; the recent window continues to retain each frame's admitted visual
KVs and controls until migration. The $W$-frame episode limit ensures that allocation
is determined before its first frame leaves the recent window. Global eviction
subsequently enforces the hard long-memory cap, including visual and control KVs.

At capacity pressure, non-anchor visual tokens are evicted globally in
ascending order of
\begin{equation}
E_{t,i}=G_{t,i}+\lambda u_t,\qquad \lambda=0.5,
\label{eq:eviction-score}
\end{equation}
before considering anchors. Long memory counts visual and control KVs. A
frame's controls are removed with its last visual KV, maintaining the hard
capacity $M_{\mathrm{KV}}$ after migration.

\subsection{Indexed Retrieval}
\label{app:method-retrieval}

Retrieval uses the question as a query to score resident long-term visual keys.
With $q_{r,h}^{\ell}$ denoting the query for question token $r$ and head $h$,
the average compatibility is
\begin{equation}
a_i^{\ell}(q)=\frac{1}{H T_q}\sum_{h=1}^{H}\sum_{r=1}^{T_q}
\operatorname{softmax}_{j}\!\left(
\frac{\langle q_{r,h}^{\ell},\widetilde k_{j,g(h)}^{\ell}\rangle}{\sqrt d}
\right)_i.
\label{eq:indexed-attention}
\end{equation}
Here, $T_q$, $H$, and $d$ are prompt length, query-head count, and head
dimension, and $g(h)$ maps a query head to its grouped key head. Scoring in
pre-RoPE space measures compatibility without position-dependent rotary phase.
The index $\ell$ ranges over the scoring layers $\mathcal L_q$. Percentile
ranks over resident long-term visual candidates give $J_i(q)$ and $S_i(q)$
in Equation~\ref{eq:retrieval-score}.

With $C_R$ recent visual and control KVs, long-term selection receives
$A_q=\max(0,M_{\mathrm{KV}}-C_R)$. Candidates are traversed in descending
$S_i(q)$, charging one visual KV and, for the first selected token of a frame,
its two controls. Candidates that do not fit are skipped. Selected tokens
are restored to chronological frame and source order, followed by the complete
recent window. If the recent window exceeds the target, it supplies the answer
context and no long-term tokens are added. The cache is ephemeral: retrieval
preserves persistent importance and both memory components.

\subsection{Chronological Position Reconstruction}
\label{app:method-positions}

Pruning produces an irregular sequence of surviving frames and spatial
locations. Each retained KV stores its source-frame identifier, three-axis
offset $o_{i,a}$, and frame span $\sigma_f$. For surviving frames
$f_1,\ldots,f_m$ in chronological order, compact positions are
\begin{equation}
\beta_1=0,\qquad \beta_r=\sum_{j<r}\sigma_{f_j},
\qquad \pi_{i,a}=\beta_r+o_{i,a},\quad i\in f_r,\ a\in\{t,h,w\}.
\end{equation}
The backend stores pre-RoPE keys and reapplies rotary encoding at
$\pi_{i,a}$ when rebuilding a selected cache. This compacts surviving frames
chronologically while preserving their within-frame temporal and spatial offsets.
The same reconstruction serves persistent-cache assembly and ephemeral
question-time reads; cached values retain their causally computed representations.

\clearpage
\subsection{Frame Updates and Question-Time Branching}
\label{app:method-update}

Algorithms~\ref{alg:frame-update} and~\ref{alg:question-read} specify the
causal update and question-time read. A state
$\mathsf Z$ contains the bank, novelty histograms and record window, episode
metadata, recent and long memory, both reference representations, the preceding
frame, and frame/position counters. A fork copies mutable state and shares
immutable tensor payloads. Each question at a shared boundary forks the
same preceding causal state; its answer state is discarded after use.

In the algorithms, a frame record $F_t$ contains selected indices
$\mathcal S_t$, visual and control KVs $\mathcal K_t$, and retention metadata.
$E$ is the open episode, and $\mathcal R$ is the recent-frame queue. The initial state has $C=N-B$, empty memories and statistics,
no reference, and $t=1$. Symbols $C,t,E,\mathcal R,\mathcal M^{\mathrm{long}}$
denote mutable fields of the supplied state $\mathsf Z$.
\textsc{WriteFrame} performs visual-token selection and prefill, returns
the frame record, and advances the position counter; probe KVs are excluded.
\textsc{CloseEpisode} applies
Appendix~\ref{app:method-retention} and leaves an empty episode unchanged;
\textsc{Evict} enforces the long-memory cap. \textsc{Admit} selects KVs in
source order and charges controls (Section~\ref{sec:method-read}).

\begin{algorithm}[htbp]
\caption{Causal evidence update}
\label{alg:frame-update}
\small
\begin{algorithmic}[1]
\Require State $\mathsf Z$, frame $X_t$, optional question $q$
\Ensure Updated state $\mathsf Z$
\Function{UpdateFrame}{$\mathsf Z,X_t,q=\varnothing$}
  \State $(s_t,u_t)\gets\Call{Novelty}{X_t,\mathsf Z}$ \Comment{Past statistics; Eq.~\ref{eq:novelty-quantile}}
  \State $r_t\gets\mathbf1[t>1\land s_t>\max(\mathsf Z.\mathrm{records})]$
  \State $\alpha_t\gets\mathbf1[t=1\lor(r_t=1\land C=N-B)]$
  \State $\eta_t\gets\mathbf1[t=1\lor r_t=1\lor |E|=W]$ \Comment{Refresh decision}
  \State $\mathsf Z.\mathrm{records}\gets\Call{LastW}{\mathsf Z.\mathrm{records}\mathbin\Vert s_t}$
  \State $b_t\gets\min(\widehat b_t,B+C)$ \Comment{$\widehat b_t$ from Eq.~\ref{eq:requested-budget}}
  \State $C\gets\min(N-B,C+B-b_t)$
  \State $F_t\gets\Call{WriteFrame}{X_t,b_t,\mathsf Z,q,u_t,\alpha_t}$
  \State $(\mathcal S_t,\mathcal K_t)\gets(F_t.\mathrm{indices},F_t.\mathrm{KVs})$
  \If{$\eta_t=1$}
    \State $\Call{CloseEpisode}{E};\quad E\gets\varnothing$
  \EndIf
  \State $E\gets E\mathbin\Vert F_t;\quad\mathcal R\gets\mathcal R\mathbin\Vert F_t$
  \While{$|\mathcal R|>W$}
    \State $F\gets\Call{PopOldest}{\mathcal R}$
    \State $\mathcal M^{\mathrm{long}}\gets\mathcal M^{\mathrm{long}}\mathbin\Vert\Call{ConsolidatedKVs}{F}$
    \State $\mathcal M^{\mathrm{long}}\gets\Call{Evict}{\mathcal M^{\mathrm{long}},M_{\mathrm{KV}}}$
  \EndWhile
  \If{$\eta_t=1$}
    \State $(\mathsf Z.\mathcal P,\mathsf Z.\mathrm{KVref})\gets(X_t[\mathcal S_t],\mathcal K_t^{\mathrm{visual}})$
  \Else
    \State $\mathsf Z.\mathcal P\gets\Call{UpdatePrototypes}{\mathsf Z.\mathcal P,X_t,\mathcal S_t}$
  \EndIf
  \State $\Call{UpdateStatistics}{\mathsf Z,X_t,s_t}$ \Comment{Novelty histograms}
  \State $\mathsf Z.\mathrm{previous}\gets X_t;\quad t\gets t+1$
  \State \Return $\mathsf Z$
\EndFunction
\end{algorithmic}
\end{algorithm}

\clearpage
\begin{algorithm}[H]
\caption{Question-time retrieval and stream continuation}
\label{alg:question-read}
\small
\begin{algorithmic}[1]
\Require Pre-frame state $\mathsf Z$, questions $\mathcal Q$, optional frame $X_t$
\Require $a$: whether $X_t$ is a scheduled frame and the stream continues
\Ensure Answers $\mathcal Y$, query-agnostic state $\mathsf Z$
\State $\mathcal Y\gets\varnothing$
\ForAll{$q\in\mathcal Q$}
  \State $\mathsf Z^q\gets\Call{Fork}{\mathsf Z}$ \Comment{Copy credit, references, and memory state}
  \If{$X_t\ne\varnothing$}
    \State $\mathsf Z^q\gets\Call{UpdateFrame}{\mathsf Z^q,X_t,q}$
  \EndIf
  \State $\mathcal V\gets\Call{LongVisualKVs}{\mathsf Z^q}$
  \State $J(q)\gets\Call{IndexedAttention}{q,\mathcal V}$ \Comment{Eq.~\ref{eq:retrieval-score}}
  \State $S(q)\gets R(G_{\mathcal V})+R(J(q))$
  \State $C_R\gets|\Call{RecentKVs}{\mathsf Z^q}|;\quad A_q\gets\max(0,M_{\mathrm{KV}}-C_R)$
  \State $\mathcal C_q\gets\Call{Admit}{\mathcal V,S(q),A_q}\mathbin\Vert\Call{RecentKVs}{\mathsf Z^q}$
  \State $\mathcal C_q\gets\Call{ReconstructPositions}{\mathcal C_q}$
  \State $\mathcal Y[q]\gets\Call{Generate}{q,\mathcal C_q};\quad\Call{Discard}{\mathsf Z^q}$
\EndFor
\If{$a$}
  \State $\mathsf Z\gets\Call{UpdateFrame}{\mathsf Z,X_t,\varnothing}$
\EndIf
\State \Return $(\mathcal Y,\mathsf Z)$
\end{algorithmic}
\end{algorithm}

%% file: sections/benchmark_tables_appendix.tex
\section{Task-Level Streaming Results}
\label{app:benchmark-tables}

We report the better HERMES results across its 4K- and 6K-token configurations. External baseline results shared with HERMES are taken from~\citet{zhang2026hermes}, while remaining baselines follow their respective papers; OVO-Bench averages are rounded uniformly from the listed task scores.

\begin{table}[htbp]
\centering
\caption{\textbf{OVO-Bench task-level results.} Accuracy (\%) for Real-Time Visual Perception and Backward Tracing. OCR: optical character recognition; ACR: action recognition; ATR: attribute recognition; STU: spatial understanding; FPD: future prediction; OJR: object recognition; EPM: episodic memory; ASI: action sequence identification; HLD: hallucination detection.}
\label{tab:ovo-details}
\scriptsize
\setlength{\tabcolsep}{1.3pt}
\renewcommand{\arraystretch}{1.08}
\begin{tabular*}{\linewidth}{@{}l@{\hspace{4pt}}cc@{\hspace{4pt}\extracolsep{\fill}}rrrrrrr@{\hspace{5pt}}rrrr@{}}
\toprule
 & & & \multicolumn{7}{c}{\textbf{Real-Time Visual Perception}} & \multicolumn{4}{c}{\textbf{Backward Tracing}} \\
\cmidrule(lr){4-10}\cmidrule(l){11-14}
\textbf{Method} & \textbf{Size} & \textbf{Frames} & \textbf{OCR} & \textbf{ACR} & \textbf{ATR} & \textbf{STU} & \textbf{FPD} & \textbf{OJR} & \textbf{Avg.} & \textbf{EPM} & \textbf{ASI} & \textbf{HLD} & \textbf{Avg.} \\
\midrule
\multicolumn{14}{l}{\textit{Proprietary Models}} \\
Gemini 1.5 Pro & -- & 1\,fps & 85.91 & 66.97 & 79.31 & 58.43 & 63.37 & 61.96 & 69.33 & 58.59 & 76.35 & 52.64 & 62.53 \\
GPT-4o & -- & 64 & 69.80 & 64.22 & 71.55 & 51.12 & 70.30 & 59.78 & 64.46 & 57.91 & 75.68 & 48.66 & 60.75 \\
\midrule
\multicolumn{14}{l}{\textit{Open-source Offline MLLMs}} \\
LongVU & 7B & 1\,fps & 55.70 & 49.54 & 59.48 & 48.31 & 68.32 & 63.04 & 57.40 & 43.10 & 66.22 & 9.14 & 39.49 \\
LLaVA-Video & 7B & 64 & 69.80 & 59.63 & 66.38 & 50.56 & 72.28 & 61.41 & 63.34 & 51.18 & 64.19 & 9.68 & 41.68 \\
InternVL2 & 8B & 64/16 & 68.46 & 58.72 & 68.97 & 44.94 & 67.33 & 55.98 & 60.73 & 43.10 & 61.49 & 27.41 & 44.00 \\
\midrule
\multicolumn{14}{l}{\textit{Open-source Online MLLMs (Training-Based)}} \\
VideoLLM-online & 8B & 2\,fps & 8.05 & 23.85 & 12.07 & 14.04 & 45.54 & 21.20 & 20.79 & 22.22 & 18.80 & 12.18 & 17.73 \\
Dispider & 7B & 1\,fps & 57.72 & 49.54 & 62.07 & 44.94 & 61.39 & 51.63 & 54.55 & 48.48 & 55.41 & 4.30 & 36.06 \\
StreamForest & 7B & 1\,fps & 68.46 & 53.21 & 71.55 & 47.75 & 65.35 & 60.87 & 61.20 & 58.92 & 64.86 & 32.26 & 52.01 \\
Streamo & 3B & 1\,fps & 78.52 & 52.29 & 67.24 & 44.38 & 55.45 & 71.20 & 61.51 & 51.18 & 57.43 & 16.67 & 41.76 \\
Streamo & 7B & 1\,fps & 79.19 & 57.80 & 75.00 & 49.44 & 64.36 & 70.11 & 65.98 & 54.55 & 52.03 & 31.72 & 46.10 \\
\midrule
\multicolumn{14}{l}{\textit{Open-source Online MLLMs (Training-Free)}} \\
\addlinespace[3pt]
LLaVA-OV & 7B & 64 & 67.79 & 55.05 & 72.41 & 48.31 & 72.28 & 62.50 & 63.06 & 57.24 & 55.41 & 18.28 & 43.64 \\
+ ReKV & 7B & 0.5\,fps & 52.35 & 54.13 & 69.83 & 43.26 & 67.33 & 57.07 & 57.33 & 57.58 & 56.08 & 18.82 & 44.16 \\
+ StreamingTOM & 7B & 0.5\,fps & 67.80 & 61.50 & \textbf{75.90} & 47.80 & 68.30 & \textbf{66.30} & 64.60 & 36.70 & 41.89 & \textbf{56.45} & 45.01 \\
+ HERMES & 7B & 0.5\,fps & \textbf{72.48} & \textbf{62.39} & 74.14 & 50.56 & \textbf{73.27} & 65.22 & 66.34 & \textbf{60.61} & \textbf{61.49} & 28.49 & \textbf{50.20} \\
\textbf{+ {\stream}} & 7B & 0.5\,fps & 71.81 & \textbf{62.39} & 72.41 & \textbf{54.49} & \textbf{73.27} & \textbf{66.30} & \textbf{66.78} & 57.91 & 58.11 & 29.03 & 48.35 \\
\addlinespace[3pt]
Qwen2.5-VL & 7B & 1\,fps & 67.79 & 55.05 & 67.24 & 42.13 & 66.34 & 60.87 & 59.90 & 51.52 & 58.78 & 23.66 & 44.65 \\
+ HERMES & 7B & 1\,fps & \textbf{85.23} & 64.22 & 71.55 & 53.37 & 74.26 & 65.22 & 68.98 & 48.48 & 62.16 & \textbf{37.63} & 49.42 \\
+ FluxMem & 7B & 1\,fps & 81.20 & 59.60 & 70.70 & 53.40 & \textbf{75.20} & 63.00 & 67.18 & 48.48 & \textbf{64.19} & 29.03 & 47.23 \\
\textbf{+ {\stream}} & 7B & 1\,fps & 80.54 & \textbf{70.64} & \textbf{75.86} & \textbf{53.93} & 72.28 & \textbf{72.83} & \textbf{71.01} & \textbf{54.55} & \textbf{64.19} & 34.41 & \textbf{51.05} \\
\addlinespace[3pt]
Qwen3-VL & 4B & 1\,fps & 80.54 & 60.55 & 72.41 & 52.25 & 76.24 & 67.39 & 68.23 & 59.93 & 60.81 & 13.44 & 44.73 \\
+ {\stream} & 4B & 1\,fps & 80.54 & 67.89 & 71.55 & 56.18 & 74.26 & 72.28 & 70.45 & 61.95 & 60.81 & 35.48 & 52.75 \\
+ HERMES & 4B & 2\,fps & 81.88 & \textbf{72.48} & \textbf{78.45} & 59.55 & \textbf{75.25} & 66.30 & 72.32 & 55.89 & 63.51 & \textbf{45.70} & 55.03 \\
\textbf{+ {\stream}} & 4B & 2\,fps & \textbf{89.93} & \textbf{72.48} & 75.86 & \textbf{61.80} & 74.26 & \textbf{78.80} & \textbf{75.52} & \textbf{62.29} & \textbf{67.57} & 35.48 & \textbf{55.11} \\
\addlinespace[3pt]
Qwen3-VL & 8B & 1\,fps & 82.55 & 64.22 & 73.28 & 57.87 & 71.29 & 64.13 & 68.89 & 55.56 & 66.89 & 11.83 & 44.76 \\
+ {\stream} & 8B & 1\,fps & 82.55 & 68.81 & 70.69 & 56.18 & 70.30 & 66.30 & 69.14 & 56.57 & 75.00 & 27.96 & 53.18 \\
+ HERMES & 8B & 2\,fps & \textbf{87.92} & \textbf{74.31} & \textbf{79.31} & 56.18 & 70.30 & 71.74 & 73.29 & 55.56 & 67.57 & 24.73 & 49.29 \\
\textbf{+ {\stream}} & 8B & 2\,fps & 87.25 & 68.81 & 76.72 & \textbf{62.36} & \textbf{74.26} & \textbf{78.26} & \textbf{74.61} & \textbf{56.57} & \textbf{70.27} & \textbf{30.11} & \textbf{52.32} \\
\bottomrule
\end{tabular*}
\end{table}
\begin{table}[htbp]
\centering
\caption{\textbf{StreamingBench Real-Time Visual Understanding (a).} Per-task accuracy (\%); task abbreviations follow StreamingBench. The two tables share the same methods and frame settings.}
\label{tab:streamingbench-details-a}
\footnotesize
\setlength{\tabcolsep}{2pt}
\renewcommand{\arraystretch}{1.08}
\begin{tabular*}{\linewidth}{@{}l@{\hspace{6pt}}c@{\hspace{6pt}}c@{\hspace{12pt}\extracolsep{\fill}}ccccc@{}}
\toprule
\textbf{Method} & \textbf{Size} & \textbf{Frames} & \textbf{OP} & \textbf{CR} & \textbf{CS} & \textbf{ATP} & \textbf{EU} \\
\midrule
\multicolumn{8}{l}{\textit{Proprietary Models}} \\
Gemini 1.5 Pro & -- & 1\,fps & 79.02 & 80.47 & 83.54 & 79.67 & 80.00 \\
GPT-4o & -- & 64 & 77.11 & 80.47 & 83.91 & 76.47 & 70.19 \\
\midrule
\multicolumn{8}{l}{\textit{Open-source Offline MLLMs}} \\
LongVU & 7B & 1\,fps & -- & -- & -- & -- & -- \\
LLaVA-Video & 7B & 64 & -- & -- & -- & -- & -- \\
InternVL2 & 8B & 64/16 & 68.12 & 60.94 & 69.40 & 77.12 & 67.70 \\
\midrule
\multicolumn{8}{l}{\textit{Open-source Online MLLMs (Training-Based)}} \\
VideoLLM-online & 8B & 2\,fps & 39.07 & 40.06 & 34.49 & 31.05 & 45.96 \\
Dispider & 7B & 1\,fps & 74.92 & 75.53 & 74.10 & 73.08 & 74.44 \\
StreamForest & 7B & 1\,fps & 83.11 & 82.81 & 82.65 & 84.26 & 77.50 \\
Streamo & 3B & 1\,fps & -- & -- & -- & -- & -- \\
Streamo & 7B & 1\,fps & -- & -- & -- & -- & -- \\
\midrule
\multicolumn{8}{l}{\textit{Open-source Online MLLMs (Training-Free)}} \\
\addlinespace[3pt]
LLaVA-OV & 7B & 64 & 78.75 & 78.12 & 80.76 & 81.19 & 71.70 \\
+ ReKV & 7B & 0.5\,fps & 76.02 & \textbf{81.25} & 77.92 & 76.90 & 66.04 \\
+ StreamingTOM & 7B & 0.5\,fps & 79.20 & 80.10 & 78.20 & 79.40 & 67.70 \\
+ HERMES & 7B & 0.5\,fps & 79.02 & \textbf{81.25} & \textbf{87.70} & 80.20 & 69.18 \\
\textbf{+ {\stream}} & 7B & 0.5\,fps & \textbf{79.84} & 79.69 & 82.65 & \textbf{84.16} & \textbf{72.33} \\
\addlinespace[3pt]
Qwen2.5-VL & 7B & 1\,fps & 77.93 & 76.56 & 78.55 & 80.86 & 76.73 \\
+ HERMES & 7B & 1\,fps & \textbf{83.65} & \textbf{81.25} & \textbf{88.01} & \textbf{87.46} & 76.73 \\
+ FluxMem & 7B & 1\,fps & 80.20 & 81.10 & 81.40 & 85.30 & 78.00 \\
\textbf{+ {\stream}} & 7B & 1\,fps & 83.11 & 74.22 & 87.07 & 83.83 & \textbf{78.62} \\
\addlinespace[3pt]
Qwen3-VL & 4B & 1\,fps & 78.32 & 75.78 & 80.76 & 78.53 & 76.10 \\
+ {\stream} & 4B & 1\,fps & 83.47 & 78.12 & 88.33 & 84.29 & 78.62 \\
+ HERMES & 4B & 2\,fps & 79.56 & 78.12 & 88.33 & \textbf{87.79} & 79.25 \\
\textbf{+ {\stream}} & 4B & 2\,fps & \textbf{86.10} & \textbf{80.47} & \textbf{92.74} & 87.13 & \textbf{81.13} \\
\addlinespace[3pt]
Qwen3-VL & 8B & 1\,fps & 79.67 & 75.78 & 82.65 & 81.73 & 74.21 \\
+ {\stream} & 8B & 1\,fps & 82.66 & 77.34 & 89.59 & 85.58 & 76.10 \\
+ HERMES & 8B & 2\,fps & 84.47 & 78.91 & 90.54 & \textbf{88.78} & 78.62 \\
\textbf{+ {\stream}} & 8B & 2\,fps & \textbf{87.47} & \textbf{81.25} & \textbf{93.38} & 86.80 & \textbf{83.02} \\
\bottomrule
\end{tabular*}
\end{table}
\begin{table}[htbp]
\centering
\caption{\textbf{StreamingBench Real-Time Visual Understanding (b).} Per-task accuracy (\%); task abbreviations follow StreamingBench. The two tables share the same methods and frame settings.}
\label{tab:streamingbench-details-b}
\footnotesize
\setlength{\tabcolsep}{2pt}
\renewcommand{\arraystretch}{1.08}
\begin{tabular*}{\linewidth}{@{}l@{\hspace{6pt}}c@{\hspace{6pt}}c@{\hspace{12pt}\extracolsep{\fill}}cccccc@{}}
\toprule
\textbf{Method} & \textbf{Size} & \textbf{Frames} & \textbf{TR} & \textbf{PR} & \textbf{SU} & \textbf{ACP} & \textbf{CT} & \textbf{Avg.} \\
\midrule
\multicolumn{9}{l}{\textit{Proprietary Models}} \\
Gemini 1.5 Pro & -- & 1\,fps & 84.74 & 77.78 & 64.23 & 71.95 & 48.70 & 75.69 \\
GPT-4o & -- & 64 & 83.80 & 66.67 & 62.19 & 69.12 & 49.22 & 73.28 \\
\midrule
\multicolumn{9}{l}{\textit{Open-source Offline MLLMs}} \\
LongVU & 7B & 1\,fps & -- & -- & -- & -- & -- & -- \\
LLaVA-Video & 7B & 64 & -- & -- & -- & -- & -- & -- \\
InternVL2 & 8B & 64/16 & 62.93 & 59.26 & 53.25 & 54.96 & 56.48 & 63.72 \\
\midrule
\multicolumn{9}{l}{\textit{Open-source Online MLLMs (Training-Based)}} \\
VideoLLM-online & 8B & 2\,fps & 32.40 & 31.48 & 34.16 & 42.49 & 27.89 & 35.99 \\
Dispider & 7B & 1\,fps & 59.92 & 76.14 & 62.91 & 62.16 & 45.80 & 67.63 \\
StreamForest & 7B & 1\,fps & 78.19 & 76.85 & 69.11 & 75.64 & 54.40 & 77.26 \\
Streamo & 3B & 1\,fps & -- & -- & -- & -- & -- & -- \\
Streamo & 7B & 1\,fps & -- & -- & -- & -- & -- & -- \\
\midrule
\multicolumn{9}{l}{\textit{Open-source Online MLLMs (Training-Free)}} \\
\addlinespace[3pt]
LLaVA-OV & 7B & 64 & 72.59 & 72.22 & 63.82 & 66.01 & 38.34 & 71.34 \\
+ ReKV & 7B & 0.5\,fps & 66.04 & 69.44 & 60.98 & 64.31 & \textbf{49.22} & 69.22 \\
+ StreamingTOM & 7B & 0.5\,fps & 68.90 & 69.40 & 60.00 & 64.60 & 46.30 & 70.10 \\
+ HERMES & 7B & 0.5\,fps & 71.96 & 73.15 & 66.26 & \textbf{69.41} & 43.52 & 73.23 \\
\textbf{+ {\stream}} & 7B & 0.5\,fps & \textbf{73.52} & \textbf{75.00} & \textbf{68.29} & \textbf{69.41} & 40.41 & \textbf{73.55} \\
\addlinespace[3pt]
Qwen2.5-VL & 7B & 1\,fps & 76.95 & 80.56 & 65.45 & 65.72 & 52.85 & 73.31 \\
+ HERMES & 7B & 1\,fps & \textbf{86.60} & 82.41 & 76.02 & \textbf{73.94} & 46.63 & \textbf{79.44} \\
+ FluxMem & 7B & 1\,fps & 83.80 & 80.60 & 65.90 & 69.60 & \textbf{52.10} & 76.40 \\
\textbf{+ {\stream}} & 7B & 1\,fps & 82.55 & \textbf{83.33} & \textbf{78.05} & 70.25 & 44.04 & 77.56 \\
\addlinespace[3pt]
Qwen3-VL & 4B & 1\,fps & 75.08 & 80.56 & 63.01 & 67.05 & 55.32 & 73.24 \\
+ {\stream} & 4B & 1\,fps & 81.62 & 81.48 & 71.14 & 70.74 & 50.53 & 77.80 \\
+ HERMES & 4B & 2\,fps & 85.98 & \textbf{85.19} & 72.36 & 74.22 & 43.52 & 78.40 \\
\textbf{+ {\stream}} & 4B & 2\,fps & \textbf{88.47} & \textbf{85.19} & \textbf{73.98} & \textbf{75.92} & \textbf{52.85} & \textbf{81.52} \\
\addlinespace[3pt]
Qwen3-VL & 8B & 1\,fps & 77.88 & 81.48 & 61.79 & 65.34 & 56.91 & 74.12 \\
+ {\stream} & 8B & 1\,fps & 80.69 & 80.56 & 68.70 & 68.18 & 56.38 & 77.48 \\
+ HERMES & 8B & 2\,fps & \textbf{88.79} & \textbf{87.96} & \textbf{74.39} & \textbf{79.32} & 48.70 & 81.32 \\
\textbf{+ {\stream}} & 8B & 2\,fps & 87.23 & 82.41 & 72.76 & 75.92 & \textbf{56.48} & \textbf{81.80} \\
\bottomrule
\end{tabular*}
\end{table}

%% file: sections/ablation_appendix.tex
\section{Ablation Settings and Scoring}
\label{app:ablation-details}

All rows in Tables~\ref{tab:ablation-components}
and~\ref{tab:ablation-resources} use the same 2,495-question StreamingBench
Real-Time set and report question-level accuracy. The reference configuration
uses Qwen3-VL-8B at 2 FPS, $B=72$, $K=24$, $W=32$, and
$M_{\mathrm{KV}}=4096$. Query scoring uses
the deepest 30\% of layers. Input settings are fixed at 357,376 maximum
pixels for model input and a 552,960-pixel decode limit. Each variant changes
only the indicated component or parameter.

Fixed per-frame budgeting replaces novelty-adaptive allocation with a
72-token allowance.
Uniform token selection replaces importance-based selection within each frame
while preserving the adaptive writing-budget policy.

Arrival-locked retention assigns immutable long-term token identities at
arrival using the same scoring rule as Full. At episode prefix length $r$,
let $A_E(r)$ denote the anchor visual-plus-control cost and $n_E(r)$ the
number of non-anchor frames. The available non-anchor visual quota is
$V_E(r)=\max(0,\lfloor Kr\rfloor-A_E(r)-2n_E(r))$.
Each non-anchor arrival receives $V_E(r)-V_E(r-1)$ slots for its
highest-scoring tokens; complete anchors retain their protection.
The total assigned visual quota at closure matches joint selection.
Both variants preserve all admitted KVs in the same recent window and
migrate them at the same window-exit time, with the same global eviction
and Read rules. Different selected frame support can give different actual
control-token occupancy under the common capacity bound.
FIFO changes global overflow eviction to arrival order, preserving
episode-level selection and preferential anchor retention.

Importance-only and question-only reading use $R(G_i)$ and $R(J_i(q))$,
respectively, in place of their sum, retaining the same answer-cache target.
Full-cache reading exposes all resident long and recent KVs;
its answer context therefore follows resident-memory size rather than the
4,096-KV target used by indexed retrieval.
Query-depth sensitivity changes the selected scoring layers from the
deepest 30\% to the deepest 10\%.

\subsection{Recent-Window Occupancy and Long-Term Access}
\label{app:resource-access}

The resource variants change the capacity available for historical evidence
in an answer. Let $w\leq W$ be the number of recent frames after any
question-time frame update, and let $\bar b_R$ be their average allocated
visual-token count. Including two control KVs per frame, recent occupancy
and the remaining long-term retrieval allowance are
\begin{equation}
C_R=w(\bar b_R+2),\qquad
A_q=\max\{0,M_{\mathrm{KV}}-w(\bar b_R+2)\}.
\label{eq:ablation-history-allowance}
\end{equation}
For a full window, $A_q=0$ whenever
$\bar b_R\geq M_{\mathrm{KV}}/W-2$.
At the nominal writing rate $\bar b_R=B=72$, this gives
\begin{equation}
\begin{array}{c|r|r|r}
(W,M_{\mathrm{KV}}) & C_R & A_q &
\text{Zero-allowance threshold for }\bar b_R\\
\hline
(32,4096) & 2368 & 1728 & 126\\
(64,4096) & 4736 & 0 & 62\\
(32,2048) & 2368 & 0 & 62
\end{array}
\label{eq:ablation-capacity-examples}
\end{equation}
Thus, doubling $W$ or halving $M_{\mathrm{KV}}$ lowers the threshold from
126 to 62 visual tokens per frame, below the nominal rate of 72.
These configurations can leave no capacity for long-term evidence in an
answer even when that evidence remains stored. Reducing $M_{\mathrm{KV}}$
also lowers the persistent long-memory limit, so more stored evidence may
be evicted before a question arrives.

Actual $\bar b_R$ varies with adaptive allocation; the exact condition for
exhausting long-term retrieval capacity is $C_R\geq M_{\mathrm{KV}}$.
The complete recent window then supplies the answer context. Long-term KVs
are omitted from that answer while remaining in persistent memory, so older
evidence can become inaccessible to the current question.

%% file: sections/retake_comparison_appendix.tex
\section{\texorpdfstring{Relationship to {\re} and {\ada}}{Relationship to ReTAKE and AdaReTAKE}}
\label{app:retake-comparison}

\textbf{Name and shared motivation.}
The name {\stream} acknowledges the inspiration of {\re} and
{\ada}~\citep{wang2024retake,wang2025adaretake}.
In {\re}, the name abbreviates \emph{REducing TemporAl and Knowledge rEdundancy}.
We retain this name to reflect the shared goal of reducing visual and KV
redundancy, and add \emph{Streaming} to identify the setting of continuously
arriving video and questions. The shared methodological ideas are training-free
compression, visual change as a selection signal, and attention-guided KV
selection with protection for important visual evidence.

\textbf{Prior compression designs.}
{\re} combines DPSelect, which selects keyframes using inter-frame distance
peaks, with PivotKV, which preserves pivot tokens and compresses other tokens
during chunked prefill~\citep{wang2024retake}.
{\ada} allocates compression ratios across video chunks and model layers,
using temporal variation and prompt attention to retain informative
KVs~\citep{wang2025adaretake}. Its temporal allocation distributes a context
budget over the supplied video's chunks. These designs expand the amount
of video that fits into the model context. Streaming additionally requires
maintaining reusable history before future questions are known, with bounded
storage and timely access throughout continued ingestion.

\textbf{Causal allocation to incoming frames.}
{\stream} allocates visual tokens before prefill using only the observed
stream. A budget bank transfers unused capacity from redundant frames to
informative ones while bounding average token admission. This supports
continuous processing without requiring the complete video length or a
budget allocation over all future chunks. The allocation also selects
within-frame tokens and maintains evolving visual prototypes to represent
previous observations.

\textbf{Joint retention under bounded storage.}
{\stream} keeps admitted KVs in a recent window and jointly selects
long-term evidence from accumulated candidates under an episode quota.
This gives earlier and later evidence a shared allocation opportunity.
The selected KVs migrate into bounded long-term memory, where global eviction
controls storage as the stream grows. All decoder layers share the retained
token indices. These mechanisms coordinate admission, recent residency,
and long-term retention, providing memory bounds independent of stream
duration.

\textbf{Shared history and question-conditioned access.}
{\stream} preserves shared evidence before future questions are known.
When a question arrives, it serves as a query to retrieve a compact context
using both persistent importance and question relevance.
Retrieval operates on stored KVs, and answering leaves the persistent
history unchanged, allowing subsequent questions to reuse that history
while video ingestion continues.

\textbf{Comparison with closest training-free methods.}
Table~\ref{tab:prior-mechanism-comparison} contrasts {\stream} against closely related compression and retrieval approaches across all three memory-lifecycle stages and capacity bounds.

\begin{table}[!htbp]
\centering
\caption{Mechanism-level comparison with closest training-free visual/KV compression and retrieval methods across allocation (Write), retention (Retain), retrieval (Read), and stream-length bounds.}
\label{tab:prior-mechanism-comparison}
\resizebox{\linewidth}{!}{%
\begin{tabular}{@{}lllll@{}}
\toprule
\textbf{Method} & \textbf{Allocation (Write)} & \textbf{Retention (Retain)} & \textbf{Retrieval (Read)} & \textbf{Bounded Cache} \\
\midrule
{\re} / {\ada} & Offline (full video / prompt) & Offline chunk/layer pruning & None at answer time & Offline context only \\
StreamingTOM & Fixed per-frame token budget & 4-bit quantized store & Similarity retrieval & Unbounded store \\
InfiniPot-V & Fixed per-frame admission & Arrival-locked KV eviction & None (static cache) & Bounded \\
HERMES & Fixed chunk prefill & Arrival-locked hierarchical KVs & None (static cache) & Bounded \\
FluxMem & Arrival-time token compression & Arrival-locked decisions & None (static cache) & Token compression only \\
ReKV & Uncompressed / offloaded frames & None (full history store) & Query-only similarity & Unbounded store \\
\textbf{{\stream}} & \textbf{Causal budget bank ($C_t$) + anchors} & \textbf{Delayed episode-closure joint ($G_{t,i}$)} & \textbf{Non-destructive rank-sum $R(G_i)+R(J_i(q))$} & \textbf{Strict Eqs.~\eqref{eq:persistent-bound}--\eqref{eq:answer-bound}} \\
\bottomrule
\end{tabular}%
}
\end{table}

%% file: sections/resource_comparison_appendix.tex
\section{Resource Accounting for the LLaVA Comparison}
\label{app:resource-comparison}

We distinguish persistent video KVs, answer-time video KVs, and the physical
GPU footprint, which includes weights, auxiliary state, temporary tensors,
and allocator reservation. The LLaVA HERMES accuracy in
Table~\ref{tab:streaming-results} uses its reported 4K configuration;
the controlled efficiency comparison in Section~\ref{sec:efficiency-analysis}
uses its released 6000-token setting.

\textbf{Accounting for recent memory.}
Our LLaVA reference uses $N=196$, $B=128$, $K=32$, $W=8$, and
$M_{\mathrm{KV}}=4894$. This backbone has no per-frame vision-boundary
tokens. The budget bank bounds recent video KVs by $WB+N-B=1092$, so
long-term memory, recent memory, and the 14-token fixed prefix together
occupy at most $4894+1092+14=6000$ decoder positions per layer.
The answer exposes at most 4894 video KVs, including recent evidence.
The 4894 setting therefore explicitly accounts for recent residency.

\textbf{Measured resource and response costs.}
Table~\ref{tab:llava-resource-service} compares the same LLaVA-OneVision-7B
weights in FP16 on one H100, with identical decoded frames at 0.5 FPS and
$384\times384$ vision inputs. It covers the 37 videos and 185 question
arrivals used in Section~\ref{sec:efficiency-analysis}. Our $W=8$ reference
processes frames individually; HERMES uses 16-frame chunks. Each retains
its prompt and software configuration. Our allocator uses
\texttt{expandable\_segments:True}; HERMES uses its default allocator.

\begin{table}[!htbp]
\centering
\caption{LLaVA resource and response measurements on 185 common questions.
Video-KV counts exclude fixed prefixes and question/answer text.
Latencies are medians; physical memory is the cohort maximum, measured
by 10\,ms NVML sampling and query-boundary readings.}
\label{tab:llava-resource-service}
\begin{tabular}{lrr}
\toprule
Measurement & HERMES (6000) & {\stream} \\
\midrule
Resident video KVs, median / maximum & 6000 / 6000 & 4050 / 5983 \\
Answer video KVs, median / maximum & 6000 / 6000 & 4050 / 4894 \\
Physical GPU peak (GB) & 24.80 & 22.06 \\
Pending frames at query, median / maximum & 6 / 15 & 0 / 0 \\
Pending-frame processing (ms) & 381.75 & 0.01 \\
TTFT after pending-frame processing (ms) & 72.10 & 148.42 \\
TTFT from question arrival (ms) & 454.83 & 148.43 \\
\bottomrule
\end{tabular}
\end{table}

HERMES answers from its retained history, reaching 6013 positions per layer
including its 13-token prefix. Our maximum answer history is 18.4\% smaller.
HERMES's pending-frame cost includes vision encoding and compression;
our timed answer path includes activation-frame prefill, retrieval, and
first-token generation with vision features already available.
Including these outstanding operations, our median TTFT is $3.06\times$
lower. A separate serialized write profile on the same videos gives
79.20\,ms/frame for our one-frame processing and 32.32\,ms/frame for
HERMES's 16-frame batching; our source-time factor of 0.0394 leaves
approximately $25\times$ headroom at 0.5 FPS.

\textbf{Long-stream residency.}
On the shared 1024-frame video in Figure~\ref{fig:overview}(e), our
resident/answer video-KV counts are 5897/4894, versus HERMES's 6000/6000.
Including recent memory and auxiliary state, physical peaks are
20.20 versus 23.14\,GB, a 12.7\% reduction.
From 512 to 1536 frames, our answer history stays at 4894 KVs and physical
peak rises only from 20.18 to 20.32\,GB. These measurements connect
bounded persistent storage and compact answer access to the complete
implementation footprint.

%% file: references.bib
@inproceedings{xiao2026mukv,
  title = {{MuKV}: Multi-Grained {KV} Cache Compression for Long Streaming Video Question-Answering},
  author = {Xiao, Junbin and Chen, Jiajun and Sun, Tianxiang and Yang, Xun and Yao, Angela},
  booktitle = {Proceedings of the IEEE/CVF Conference on Computer Vision and Pattern Recognition},
  pages = {11381--11391},
  year = {2026},
  url = {https://arxiv.org/abs/2605.22269}
}

@inproceedings{chen2026streamkv,
  title = {{StreamKV}: Streaming Video Question-Answering with Segment-based {KV} Cache Retrieval and Compression},
  author = {Chen, Yilong and Bai, Xiang and Wang, Zhibin and Bai, Chengyu and Dai, Yuhan and Lu, Ming},
  booktitle = {Proceedings of the AAAI Conference on Artificial Intelligence},
  volume = {40},
  pages = {3120--3128},
  year = {2026},
  doi = {10.1609/aaai.v40i4.37305},
  url = {https://doi.org/10.1609/aaai.v40i4.37305}
}

@inproceedings{wang2025streambridge,
  title = {{StreamBridge}: Turning Your Offline Video Large Language Model into a Proactive Streaming Assistant},
  author = {Wang, Haibo and Feng, Bo and Lai, Zhengfeng and Xu, Mingze and Li, Shiyu and Ge, Weifeng and Dehghan, Afshin and Cao, Meng and Huang, Ping},
  booktitle = {Advances in Neural Information Processing Systems},
  year = {2025},
  url = {https://arxiv.org/abs/2505.05467}
}

@inproceedings{yao2025timechatonline,
  title = {{TimeChat-Online}: 80\% Visual Tokens are Naturally Redundant in Streaming Videos},
  author = {Yao, Linli and Li, Yicheng and Wei, Yuancheng and Li, Lei and Ren, Shuhuai and Liu, Yuanxin and Ouyang, Kun and Wang, Lean and Li, Shicheng and Li, Sida and Kong, Lingpeng and Liu, Qi and Zhang, Yuanxing and Sun, Xu},
  booktitle = {Proceedings of the 33rd ACM International Conference on Multimedia},
  pages = {10807--10816},
  year = {2025},
  url = {https://arxiv.org/abs/2504.17343}
}

@inproceedings{kim2025infinipotv,
  title = {{InfiniPot-V}: Memory-Constrained {KV} Cache Compression for Streaming Video Understanding},
  author = {Kim, Minsoo and Shim, Kyuhong and Choi, Jungwook and Chang, Simyung},
  booktitle = {Advances in Neural Information Processing Systems},
  year = {2025},
  url = {https://arxiv.org/abs/2506.15745}
}

@article{shen2026simplestream,
  title = {A Simple Baseline for Streaming Video Understanding},
  author = {Shen, Yujiao and Tian, Shulin and Yang, Jingkang and Liu, Ziwei},
  journal = {arXiv preprint arXiv:2604.02317},
  year = {2026},
  url = {https://arxiv.org/abs/2604.02317}
}

@inproceedings{zhang2026thinkingqwenvl,
  title = {Progressive Online Video Understanding with Evidence-Aligned Timing and Transparent Decisions},
  author = {Zhang, Kecheng and Yang, Zongxin and Han, Mingfei and Hao, Haihong and Zhuge, Yunzhi and Li, Changlin and Zhao, Junhan and Li, Zhihui and Chang, Xiaojun},
  booktitle = {International Conference on Learning Representations},
  year = {2026},
  url = {https://arxiv.org/abs/2604.18459}
}

@inproceedings{azad2026streamready,
  title = {{StreamReady}: Learning What to Answer and When in Long Streaming Videos},
  author = {Azad, Shehreen and Vineet, Vibhav and Rawat, Yogesh Singh},
  booktitle = {Proceedings of the IEEE/CVF Conference on Computer Vision and Pattern Recognition},
  year = {2026},
  url = {https://arxiv.org/abs/2603.08620}
}

@inproceedings{dorovatas2025recurrent,
  title = {Recurrent Attention-based Token Selection for Efficient Streaming {Video-LLMs}},
  author = {Dorovatas, Vaggelis and Seifi, Soroush and Gupta, Gunshi and Aljundi, Rahaf},
  booktitle = {Advances in Neural Information Processing Systems},
  year = {2025},
  url = {https://arxiv.org/abs/2510.17364}
}

@inproceedings{azad2025hierarq,
  title = {{HierarQ}: Task-Aware Hierarchical {Q-Former} for Enhanced Video Understanding},
  author = {Azad, Shehreen and Vineet, Vibhav and Rawat, Yogesh Singh},
  booktitle = {Proceedings of the IEEE/CVF Conference on Computer Vision and Pattern Recognition},
  year = {2025},
  url = {https://arxiv.org/abs/2503.08585}
}

@inproceedings{zhang2025flashvstream,
  title = {{Flash-VStream}: Efficient Real-Time Understanding for Long Video Streams},
  author = {Zhang, Haoji and Wang, Yiqin and Tang, Yansong and Liu, Yong and Feng, Jiashi and Jin, Xiaojie},
  booktitle = {Proceedings of the IEEE/CVF International Conference on Computer Vision},
  year = {2025},
  url = {https://arxiv.org/abs/2506.23825}
}

@inproceedings{huang2025ovbench,
  title = {Online Video Understanding: {OVBench} and {VideoChat-Online}},
  author = {Huang, Zhenpeng and Li, Xinhao and Li, Jiaqi and Wang, Jing and Zeng, Xiangyu and Liang, Cheng and Wu, Tao and Chen, Xi and Li, Liang and Wang, Limin},
  booktitle = {Proceedings of the IEEE/CVF Conference on Computer Vision and Pattern Recognition},
  year = {2025},
  url = {https://arxiv.org/abs/2501.00584}
}

@inproceedings{xu2026streamingvlm,
  title = {{StreamingVLM}: Real-Time Understanding for Infinite Video Streams},
  author = {Xu, Ruyi and Xiao, Guangxuan and Chen, Yukang and He, Liuning and Peng, Kelly and Lu, Yao and Han, Song},
  booktitle = {International Conference on Learning Representations},
  year = {2026},
  url = {https://arxiv.org/abs/2510.09608}
}

@article{bai2025qwen3vl,
  title = {{Qwen3-VL} Technical Report},
  author = {Bai, Shuai and Cai, Yuxuan and Chen, Ruizhe and others},
  journal = {arXiv preprint arXiv:2511.21631},
  year = {2025},
  url = {https://arxiv.org/abs/2511.21631}
}

@article{lin2024streamingbench,
  title = {{StreamingBench}: Assessing the Gap for {MLLMs} to Achieve Streaming Video Understanding},
  author = {Lin, Junming and Fang, Zheng and Chen, Chi and Wan, Zihao and Luo, Fuwen and Li, Peng and Liu, Yang and Sun, Maosong},
  journal = {arXiv preprint arXiv:2411.03628},
  year = {2024},
  url = {https://arxiv.org/abs/2411.03628}
}

@article{fu2024videomme,
  title = {{Video-MME}: The First-Ever Comprehensive Evaluation Benchmark of Multi-modal {LLMs} in Video Analysis},
  author = {Fu, Chaoyou and Dai, Yuhan and Luo, Yongdong and Li, Lei and Ren, Shuhuai and Zhang, Renrui and Wang, Zihan and Zhou, Chenyu and Shen, Yunhang and Zhang, Mengdan and others},
  journal = {arXiv preprint arXiv:2405.21075},
  year = {2024},
  url = {https://arxiv.org/abs/2405.21075}
}

@inproceedings{chen2024videollmonline,
  title = {{VideoLLM-online}: Online Video Large Language Model for Streaming Video},
  author = {Chen, Joya and Lv, Zhaoyang and Wu, Shiwei and Lin, Kevin Qinghong and Song, Chenan and Gao, Difei and Liu, Jia-Wei and Gao, Ziteng and Mao, Dongxing and Shou, Mike Zheng},
  booktitle = {Proceedings of the IEEE/CVF Conference on Computer Vision and Pattern Recognition},
  year = {2024},
  url = {https://arxiv.org/abs/2406.11816}
}

@article{wang2024mmduet,
  title = {{VideoLLM} Knows When to Speak: Enhancing Time-Sensitive Video Comprehension with Video-Text Duet Interaction Format},
  author = {Wang, Yueqian and Meng, Xiaojun and Wang, Yuxuan and Liang, Jianxin and Wei, Jiansheng and Zhang, Huishuai and Zhao, Dongyan},
  journal = {arXiv preprint arXiv:2411.17991},
  year = {2024},
  url = {https://arxiv.org/abs/2411.17991}
}

@inproceedings{fu2025vispeak,
  title = {{ViSpeak}: Visual Instruction Feedback in Streaming Videos},
  author = {Fu, Shenghao and Yang, Qize and Li, Yuan-Ming and Peng, Yi-Xing and Lin, Kun-Yu and Wei, Xihan and Hu, Jian-Fang and Xie, Xiaohua and Zheng, Wei-Shi},
  booktitle = {Proceedings of the IEEE/CVF International Conference on Computer Vision},
  year = {2025},
  url = {https://arxiv.org/abs/2503.12769}
}

@article{xia2025streamo,
  title = {Streaming Video Instruction Tuning},
  author = {Xia, Jiaer and Chen, Peixian and Zhang, Mengdan and Sun, Xing and Zhou, Kaiyang},
  journal = {arXiv preprint arXiv:2512.21334},
  year = {2025},
  url = {https://arxiv.org/abs/2512.21334}
}

@article{xiong2025streamchat,
  title = {Streaming Video Understanding and Multi-round Interaction with Memory-enhanced Knowledge},
  author = {Xiong, Haomiao and Yang, Zongxin and Yu, Jiazuo and Zhuge, Yunzhi and Zhang, Lu and Zhu, Jiawen and Lu, Huchuan},
  journal = {arXiv preprint arXiv:2501.13468},
  year = {2025},
  url = {https://arxiv.org/abs/2501.13468}
}

@inproceedings{zeng2025streamforest,
  title = {{StreamForest}: Efficient Online Video Understanding with Persistent Event Memory},
  author = {Zeng, Xiangyu and Qiu, Kefan and Zhang, Qingyu and Li, Xinhao and Wang, Jing and Li, Jiaxin and Yan, Ziang and Tian, Kun and Tian, Meng and Zhao, Xinhai and Wang, Yi and Wang, Limin},
  booktitle = {Advances in Neural Information Processing Systems},
  year = {2025},
  url = {https://arxiv.org/abs/2509.24871}
}

@inproceedings{liang2026oasis,
  title = {{OASIS}: On-Demand Hierarchical Event Memory for Streaming Video Reasoning},
  author = {Liang, Zhijia and Li, Jiaming and Chen, Weikai and Zhang, Yanhao and Lu, Haonan and Li, Guanbin},
  booktitle = {Proceedings of the IEEE/CVF Conference on Computer Vision and Pattern Recognition},
  year = {2026},
  url = {https://arxiv.org/abs/2604.17052}
}

@article{yang2025streamagent,
  title = {{StreamAgent}: Towards Anticipatory Agents for Streaming Video Understanding},
  author = {Yang, Haolin and Tang, Feilong and Zhao, Lingxiao and Zhuang, Xinlin and Lu, Yifan and An, Xiang and Hu, Ming and Zhang, Xiaofeng and Swikir, Abdalla and He, Junjun and Ge, Zongyuan and Khan, Muhammad Haris and Razzak, Imran},
  journal = {arXiv preprint arXiv:2508.01875},
  year = {2025},
  url = {https://arxiv.org/abs/2508.01875}
}

@inproceedings{xie2026fluxmem,
  title = {{FluxMem}: Adaptive Hierarchical Memory for Streaming Video Understanding},
  author = {Xie, Yiweng and He, Bo and Wang, Junke and Zheng, Xiangyu and Ye, Ziyi and Wu, Zuxuan},
  booktitle = {Proceedings of the IEEE/CVF Conference on Computer Vision and Pattern Recognition},
  year = {2026},
  url = {https://arxiv.org/abs/2603.02096}
}

@inproceedings{di2025rekv,
  title = {Streaming Video Question-Answering with In-context Video {KV}-Cache Retrieval},
  author = {Di, Shangzhe and Yu, Zhelun and Zhang, Guanghao and Li, Haoyuan and Zhong, Tao and Cheng, Hao and Li, Bolin and He, Wanggui and Shu, Fangxun and Jiang, Hao},
  booktitle = {International Conference on Learning Representations},
  year = {2025},
  url = {https://arxiv.org/abs/2503.00540}
}

@article{zhang2026hermes,
  title = {{HERMES}: {KV} Cache as Hierarchical Memory for Efficient Streaming Video Understanding},
  author = {Zhang, Haowei and Yang, Shudong and Fu, Jinlan and Ng, See-Kiong and Qiu, Xipeng},
  journal = {arXiv preprint arXiv:2601.14724},
  year = {2026},
  url = {https://arxiv.org/abs/2601.14724}
}

@inproceedings{chen2026streamingtom,
  title = {{StreamingTOM}: Streaming Token Compression for Efficient Video Understanding},
  author = {Chen, Xueyi and Tao, Keda and Shao, Kele and Wang, Huan},
  booktitle = {Proceedings of the IEEE/CVF Conference on Computer Vision and Pattern Recognition},
  year = {2026},
  url = {https://arxiv.org/abs/2510.18269}
}

@article{shen2024longvu,
  title = {{LongVU}: Spatiotemporal Adaptive Compression for Long Video-Language Understanding},
  author = {Shen, Xiaoqian and Xiong, Yunyang and Zhao, Changsheng and Wu, Lemeng and Chen, Jun and Zhu, Chenchen and Liu, Zechun and Xiao, Fanyi and Varadarajan, Balakrishnan and Bordes, Florian and Liu, Zhuang and Xu, Hu and Kim, Hyunwoo J. and Soran, Bilge and Krishnamoorthi, Raghuraman and Elhoseiny, Mohamed and Chandra, Vikas},
  journal = {arXiv preprint arXiv:2410.17434},
  year = {2024},
  url = {https://arxiv.org/abs/2410.17434}
}

@article{shen2025fastvid,
  title = {{FastVID}: Dynamic Density Pruning for Fast Video Large Language Models},
  author = {Shen, Leqi and Gong, Guoqiang and He, Tao and Zhang, Yifeng and Liu, Pengzhang and Zhao, Sicheng and Ding, Guiguang},
  journal = {arXiv preprint arXiv:2503.11187},
  year = {2025},
  url = {https://arxiv.org/abs/2503.11187}
}

@inproceedings{tao2025dycoke,
  title = {{DyCoke}: Dynamic Compression of Tokens for Fast Video Large Language Models},
  author = {Tao, Keda and Qin, Can and You, Haoxuan and Sui, Yang and Wang, Huan},
  booktitle = {Proceedings of the IEEE/CVF Conference on Computer Vision and Pattern Recognition},
  year = {2025},
  url = {https://arxiv.org/abs/2411.15024}
}

@article{shao2025holitom,
  title = {{HoliTom}: Holistic Token Merging for Fast Video Large Language Models},
  author = {Shao, Kele and Tao, Keda and Qin, Can and You, Haoxuan and Sui, Yang and Wang, Huan},
  journal = {arXiv preprint arXiv:2505.21334},
  year = {2025},
  url = {https://arxiv.org/abs/2505.21334}
}

@article{wang2024retake,
  title = {{ReTaKe}: Reducing Temporal and Knowledge Redundancy for Long Video Understanding},
  author = {Wang, Xiao and Si, Qingyi and Wu, Jianlong and Zhu, Shiyu and Cao, Li and Nie, Liqiang},
  journal = {arXiv preprint arXiv:2412.20504},
  year = {2024},
  url = {https://arxiv.org/abs/2412.20504}
}

@inproceedings{wang2025adaretake,
  title = {{\ada}: Adaptive Redundancy Reduction to Perceive Longer for Video-language Understanding},
  author = {Wang, Xiao and Si, Qingyi and Wu, Jianlong and Zhu, Shiyu and Cao, Li and Nie, Liqiang},
  booktitle = {Findings of the Association for Computational Linguistics: ACL 2025},
  year = {2025},
  url = {https://aclanthology.org/2025.findings-acl.283/}
}

@inproceedings{jiang2026memento,
  title = {{Memento}: Toward an All-Day Proactive Assistant for Ultra-Long Streaming Video},
  author = {Jiang, Hongxiang and Ge, Zengrui and Chen, Guo and Wang, Qixiong and Jiao, Jile and Feng, Xuetao and Wang, Yuan and Wang, Yan},
  booktitle = {International Conference on Learning Representations},
  year = {2026},
  url = {https://openreview.net/forum?id=FtdbdoGbk3}
}

@article{li2025ovobench,
  title = {{OVO-Bench}: How Far is Your Video-LLMs from Real-World Online Video Understanding?},
  author = {Li, Yifei and Niu, Junbo and Miao, Ziyang and Ge, Chunjiang and Zhou, Yuanhang and He, Qihao and Dong, Xiaoyi and Duan, Haodong and Ding, Shuangrui and Qian, Rui and Zhang, Pan and Zang, Yuhang and Cao, Yuhang and He, Conghui and Wang, Jiaqi},
  journal = {arXiv preprint arXiv:2501.05510},
  year = {2025},
  url = {https://arxiv.org/abs/2501.05510}
}

@inproceedings{li2024mvbench,
  title = {{MVBench}: A Comprehensive Multi-modal Video Understanding Benchmark},
  author = {Li, Kunchang and Wang, Yali and He, Yinan and Li, Yizhuo and Wang, Yi and Liu, Yi and Wang, Zun and Xu, Jilan and Chen, Guo and Luo, Ping and Wang, Limin and Qiao, Yu},
  booktitle = {Proceedings of the IEEE/CVF Conference on Computer Vision and Pattern Recognition},
  year = {2024},
  url = {https://arxiv.org/abs/2311.17005}
}

@inproceedings{mangalam2023egoschema,
  title = {{EgoSchema}: A Diagnostic Benchmark for Very Long-form Video Language Understanding},
  author = {Mangalam, Karttikeya and Akshulakov, Raiymbek and Malik, Jitendra},
  booktitle = {Advances in Neural Information Processing Systems},
  year = {2023},
  url = {https://arxiv.org/abs/2308.09126}
}

@article{li2024llavaonevision,
  title = {{LLaVA-OneVision}: Easy Visual Task Transfer},
  author = {Li, Bo and Zhang, Yuanhan and Guo, Dong and Zhang, Renrui and Li, Feng and Zhang, Hao and Zhang, Kaichen and Zhang, Peiyuan and Li, Yanwei and Liu, Ziwei and Li, Chunyuan},
  journal = {arXiv preprint arXiv:2408.03326},
  year = {2024},
  url = {https://arxiv.org/abs/2408.03326}
}

@inproceedings{wu2024longvideobench,
  title = {{LongVideoBench}: A Benchmark for Long-context Interleaved Video-Language Understanding},
  author = {Wu, Haoning and Li, Dongxu and Chen, Bei and Li, Junnan},
  booktitle = {Advances in Neural Information Processing Systems},
  year = {2024},
  url = {https://arxiv.org/abs/2407.15754}
}

@article{bai2025qwen25vl,
  title = {{Qwen2.5-VL} Technical Report},
  author = {Bai, Shuai and Chen, Keqin and Liu, Xuejing and Wang, Jialin and Ge, Wenbin and Song, Sibo and Dang, Kai and Wang, Peng and Wang, Shijie and Tang, Jun and others},
  journal = {arXiv preprint arXiv:2502.13923},
  year = {2025},
  url = {https://arxiv.org/abs/2502.13923}
}

@inproceedings{ning2026livevlm,
  title = {{LiveVLM}: Efficient Online Video Understanding via Streaming-Oriented {KV} Cache and Retrieval},
  author = {Ning, Zhenyu and Liu, Guangda and Jin, Qihao and Li, Chengwei and Ding, Wenchao and Guo, Minyi and Zhao, Jieru},
  booktitle = {Design Automation Conference (DAC)},
  year = {2026},
  doi = {10.1145/3770743.3804012},
  url = {https://arxiv.org/abs/2505.15269}
}
